\documentclass{article}
\usepackage{iclr2027_conference,times}

\newcommand{\Entity}{\mathrm{E}}
\newcommand{\Document}{\mathrm{D}}
\newcommand{\Obs}{\mathrm{obs}}
\newcommand{\Com}{\mathrm{com}}

\newcommand{\Ops}{\mathcal{O}}

\newcommand{\Frontier}{\mathcal{F}}

\newcommand{\HE}{\mathcal{H}_{\Entity}}
\newcommand{\HD}{\mathcal{H}_{\Document}}
\newcommand{\HEt}[2]{\mathcal{H}_{\Entity,#1}^{#2}}
\newcommand{\HDt}[2]{\mathcal{H}_{\Document,#1}^{#2}}
\newcommand{\dHEt}[2]{\Delta\mathcal{H}_{\Entity,#1}^{#2}}
\newcommand{\dHDt}[2]{\Delta\mathcal{H}_{\Document,#1}^{#2}}

\newcommand{\lexmax}{\operatorname*{lexmax}}
\newcommand{\ind}{\mathbb{I}}

\usepackage{amsmath}
\usepackage{amssymb}
\usepackage{amsthm}
\usepackage{bm}
\usepackage{booktabs}
\usepackage{array}
\usepackage{tabularx}
\usepackage{graphicx}
\usepackage{mathtools}
\usepackage{placeins}
\usepackage{float}
\usepackage{xspace}
\usepackage{tikz}
\usetikzlibrary{arrows.meta,calc,positioning}
\definecolor{acquireblue}{RGB}{47,112,184}
\definecolor{writeorange}{RGB}{221,125,39}
\definecolor{verifygreen}{RGB}{72,145,100}
\definecolor{teachgold}{RGB}{196,151,40}
\usepackage{hyperref}
\usepackage{url}
\hypersetup{hidelinks}

\newtheorem{proposition}{Proposition}

\newcommand{\method}{\textsc{Acts}\xspace}

\newcolumntype{L}[1]{>{\raggedright\arraybackslash}p{#1}}
\newcolumntype{C}[1]{>{\centering\arraybackslash}p{#1}}

\title{\raggedright ACTS: Controlling Evidence Acquisition Before Writing
Questions for Search Agents}

\author{Yidan Huang, Wentao Tan, Yicheng Wang, Zhixiang Liang, Yifei Liu, Qiong Cao\\
{\normalfont Joy Future Academy}}

\iclrfinalcopy
\begin{document}

\maketitle

\begin{abstract}
Training search agents for open-world problems requires high-quality
long-horizon trajectories that remain scarce and costly. The bottleneck begins
before teacher rollout: a synthetic question can appear semantically complex
yet collapse to one lookup when its clues reside on a single page, while a
larger evidence graph may add redundancy without requiring new retrieval.
Existing synthesis methods control end-product properties such as hop count,
graph size, or question-level difficulty, but not the acquisition process
realized during task construction. This creates a \emph{search-demand gap}
between apparent complexity and realized acquisition. We introduce \method
(\emph{Acquisition-Controlled Task Synthesis}), which designs a task's
evidence-acquisition topology before writing its question. From
construction-time retrieval, \method builds linked entity and
document-navigation hypergraphs that record grounded evidence and the queries
and documents that made it reachable. Complementary search policies expand a
shared state, and a lexicographic max--min objective selects the branch subset
that maximizes the weaker of its semantic and acquired-evidence scores, with
mean quality and nonredundancy as later tie-breakers. \method separately
chooses evidence for question writing and the next construction frontier,
preserving exploration without exposing every observation to the writer.
Generated questions are screened for answer leakage and no-tool shortcuts,
then independently solved by a tool-using teacher. In matched construction,
\method increases mean committed evidence sources from 4.50 to 9.69 while
achieving a 70.17\% teacher solve rate. Under anti-contamination evaluation,
\method-trained models reach 67.61\% on full BrowseComp and 52.13\% on HLE-Text
with SFT alone, demonstrating that acquisition-controlled synthesis produces
effective supervision across diverse search settings.
\end{abstract}

\section{Introduction}
\label{sec:introduction}

Search-agent training data must teach a model not only to reason over
retrieved facts, but also to discover the right facts through tools. Consider
a question that connects three clues. If all three appear on the same page, a
teacher may solve the question after one lookup. If each intermediate document
instead reveals the entity or query needed to find the next clue, the same
semantic chain requires iterative querying, page inspection, and evidence
integration. The two questions may look equally multi-hop, but they elicit
very different search behavior. Because supervised fine-tuning (SFT) can supervise only the decisions
realized in teacher trajectories, the bottleneck begins before teacher
rollout: task construction must shape both what evidence supports a question
and how that evidence becomes available through search.

Existing pipelines construct search tasks through recursive crawling,
easy-to-hard query evolution, entity walks, graph expansion, and formal query
construction
\citep{wu2025webdancer,li2025websailor,lu2025deepdive,
xie2026quest,tao2025webshaper,liu2025webexplorer}. Recent methods also control logical
topology and source dispersion, screen shortcut risk, or verify task and
trajectory evidence
\citep{chu2026redsearcher,deng2026fortsearcher,mei2026searchart}. These
controls shape the evidence scaffold from which a question is written, but
they do not fully determine the evidence-acquisition process that the task will elicit. Even
when retrieval is used during construction, its outcomes are not jointly
selected with semantic structure as an explicit synthesis objective. The same
final evidence graph may therefore arise from a shallow lookup, repeated
retrieval, or a sequence in which one document reveals the bridge to another.
We call this mismatch between apparent semantic complexity and realized
evidence acquisition the \emph{search-demand gap}.

\begin{figure*}[!t]
    \centering
    \includegraphics[width=\textwidth]{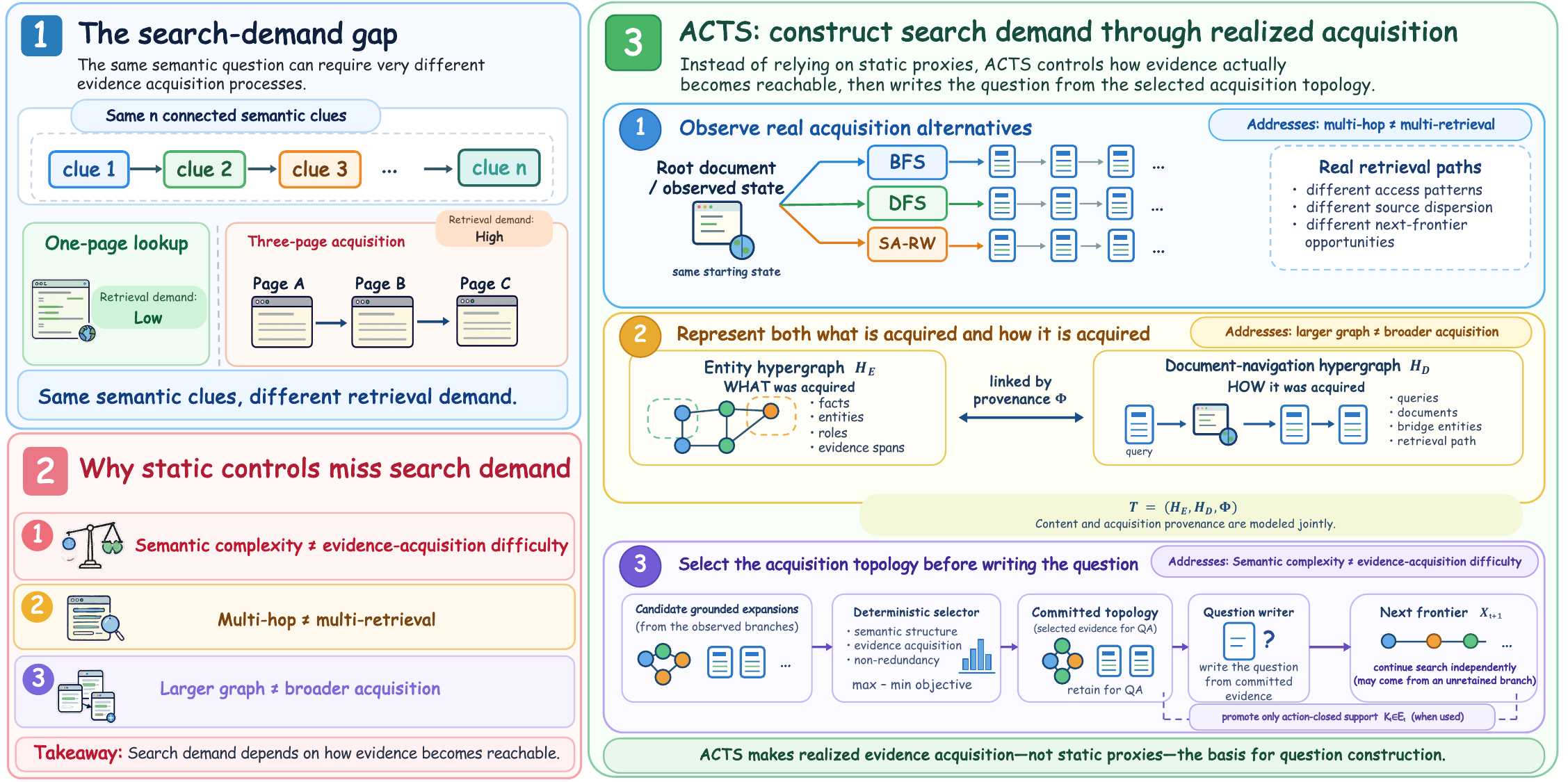}
    \caption{Static task proxies leave search demand under-specified. Questions
    with similar semantic structure can require different retrieval processes,
    while additional hops or graph elements need not broaden evidence
    acquisition. \method therefore constructs and selects a grounded
    evidence-acquisition topology before question writing.}
    \label{fig:motivation}
\end{figure*}

Figure~\ref{fig:motivation} illustrates why static complexity proxies do not
determine realized search demand and how \method moves acquisition control
before question writing.

We introduce \method (\emph{Acquisition-Controlled Task Synthesis}), which
turns evidence acquisition from a by-product of construction into an explicit
design object before question writing. This requires controlling three distinct
decisions: how acquired evidence is represented, which realized branches are
retained for writing, and where acquisition continues. A pairwise entity graph
flattens an $n$-ary fact into independent binary edges and omits the query--document
actions that exposed it. Its structure therefore cannot distinguish joint
relational evidence from its projection or reveal how that evidence became
reachable. \textbf{Linked Hypergraph Representation (LHR)} addresses both losses:
an entity hypergraph preserves grounded facts, participant roles, and evidence
spans, while a document-navigation hypergraph records the executed queries,
source and retrieved documents, and bridge entities. Provenance links the two
views into the evidence-acquisition topology that \method controls.

Representation alone does not determine which realized acquisitions should
shape the task. A fixed search policy inherits one traversal bias, while
committing every explored branch can replace useful breadth with duplicated
facts and sources. \textbf{Multi-Policy Fusion (MPF)} therefore explores with
complementary policies from a shared state and makes the retained policy subset
a construction decision. Its lexicographic max--min objective first strengthens
the weaker of semantic composition and acquired evidence, then favors quality
and nonredundancy. The selector thus retains multiple branches when they add
complementary structure, without equating more branches with a better task.

Retention and continuation serve different horizons: retention determines the
evidence exposed to the writer now, whereas continuation chooses the frontier
that can unlock evidence in the next round. Coupling them either abandons a
promising frontier when its branch is not retained or retains a redundant branch
merely to keep that frontier alive. \textbf{Retention--Continuation Decoupling
(RCD)} separates these decisions. Construction can continue from an unretained
branch while adding only the support needed to keep the committed evidence
grounded and connected.

The writer generates a question from the committed entity hypergraph.
Answer-leakage checks and a no-tool solver remove direct-answering cases; an
independent tool-using trajectory teacher then receives only the surviving question and
tools and produces the training trajectory through its own search.
Figure~\ref{fig:method-overview} summarizes this path from controlled evidence
acquisition to SFT supervision.

Our experiments follow the same construction-to-learning chain. Relative to a
single-policy ordinary-graph baseline, full \method increases the mean number of
committed evidence sources in judged-correct teacher trajectories from 4.50 to 9.69 and mean
teacher tool calls from 27.47 to 31.60, with a 70.17\% teacher solve
rate. The trajectory teacher, which never observes the construction-time hypergraphs, recovers
59.95\% of its non-answer construction-path nodes, compared with less than
1\% under mismatched controls. The resulting supervision transfers through
SFT across three student backbones and four online-search benchmarks. Under
anti-contamination evaluation, \method-trained Qwen3.8-27B reaches 67.61\% on
BrowseComp and 52.13\% on HLE-Text, while Qwen3.5-35B-A3B reaches 61.45\% on BrowseComp
\citep{wei2025browsecomp}.

Our contributions are:
\begin{itemize}
    \item We identify the search-demand gap and formulate search-task synthesis
    as controlling realized evidence acquisition before question writing.
    Linked entity and document-navigation hypergraphs jointly represent grounded
    semantic structure and its acquisition provenance.
    \item We introduce a parameterized multi-policy constructor with
    lexicographic max--min selection and retention--continuation decoupling.
    The formulation recovers single-policy ordinary-graph and hypergraph
    construction, as well as all-branch union, as special cases.
    \item We establish the construction-to-learning chain empirically:
    \method broadens committed source evidence while preserving teacher
    solvability, its construction paths reappear in independent teacher search,
    and the resulting supervision improves three student backbones across four
    search benchmarks.
\end{itemize}

\section{Related Work}
\label{sec:related}

\paragraph{Synthetic tasks for information-seeking agents.}
Existing pipelines create training tasks by crawling pages, evolving queries,
sampling structured paths, or projecting information needs into formal
constraints. WebDancer recursively follows links and composes questions from
collected pages; WebSailor expands entity graphs; DeepDive samples
knowledge-graph walks; WebExplorer evolves tasks through exploration; and
WebShaper formalizes information-seeking objectives
\citep{wu2025webdancer,li2025websailor,lu2025deepdive,
liu2025webexplorer,tao2025webshaper}. OpenSeeker distills entity subgraphs from
expanded page graphs~\citep{du2026openseeker}. OpenSeeker-v2 emphasizes
informative long trajectories~\citep{du2026openseekerv2}, while QUEST
constructs synthetic tasks with rubric trees~\citep{xie2026quest}. These methods show
that the structure of synthetic tasks matters. \method advances this direction
by selecting an evidence-acquisition topology before question writing, so the
construction record specifies both the evidence and the acquisition actions that
made it available.

\paragraph{Structural control of search demand.}
Multi-hop QA connects facts across passages
\citep{yang2018hotpotqa,trivedi2022musique,
ho2020twowikimultihopqa,talmor2018complexwebquestions}, while newer synthesis
methods explicitly target search difficulty. REDSearcher controls logical
topology and source dispersion, FORT-Searcher controls shortcut risks across
task construction and diagnoses their effects through trajectory signatures,
and SearchArt jointly verifies question--answer consistency, trajectory
quality, and retrieved evidence
\citep{chu2026redsearcher,deng2026fortsearcher,mei2026searchart}. Their
objectives make task structure, shortcut resistance, and verification explicit.
\method makes the acquisition process itself a construction variable: it compares
branch increments produced by different search policies from the same observed state,
then selects among them using both semantic content and acquisition provenance.

\paragraph{Evidence graphs and acquisition provenance.}
Graph-based systems increasingly record how evidence supports reasoning.
EviGraph builds typed claim--evidence memory during inference, SearchAtlas
reconstructs evidential query graphs from completed trajectories, and Bridge
Evidence distinguishes static document relevance from the causal value of a
document that enables later retrieval
\citep{chen2026evigraph,sang2026searchatlas,
mukhopadhyay2026bridgeevidence}. \method moves this representation to the point
of task creation. Linked entity and document-navigation hypergraphs jointly
represent grounded facts and the acquisition actions that exposed them. This
construction-time view allows alternative construction paths to be compared before
a question is written, rather than reconstructed after a trajectory is complete.

\section{\method: Acquisition-Controlled Task Synthesis}
\label{sec:method}
\label{sec:setting}

\begin{figure*}[!b]
    \centering
    \includegraphics[width=\textwidth]{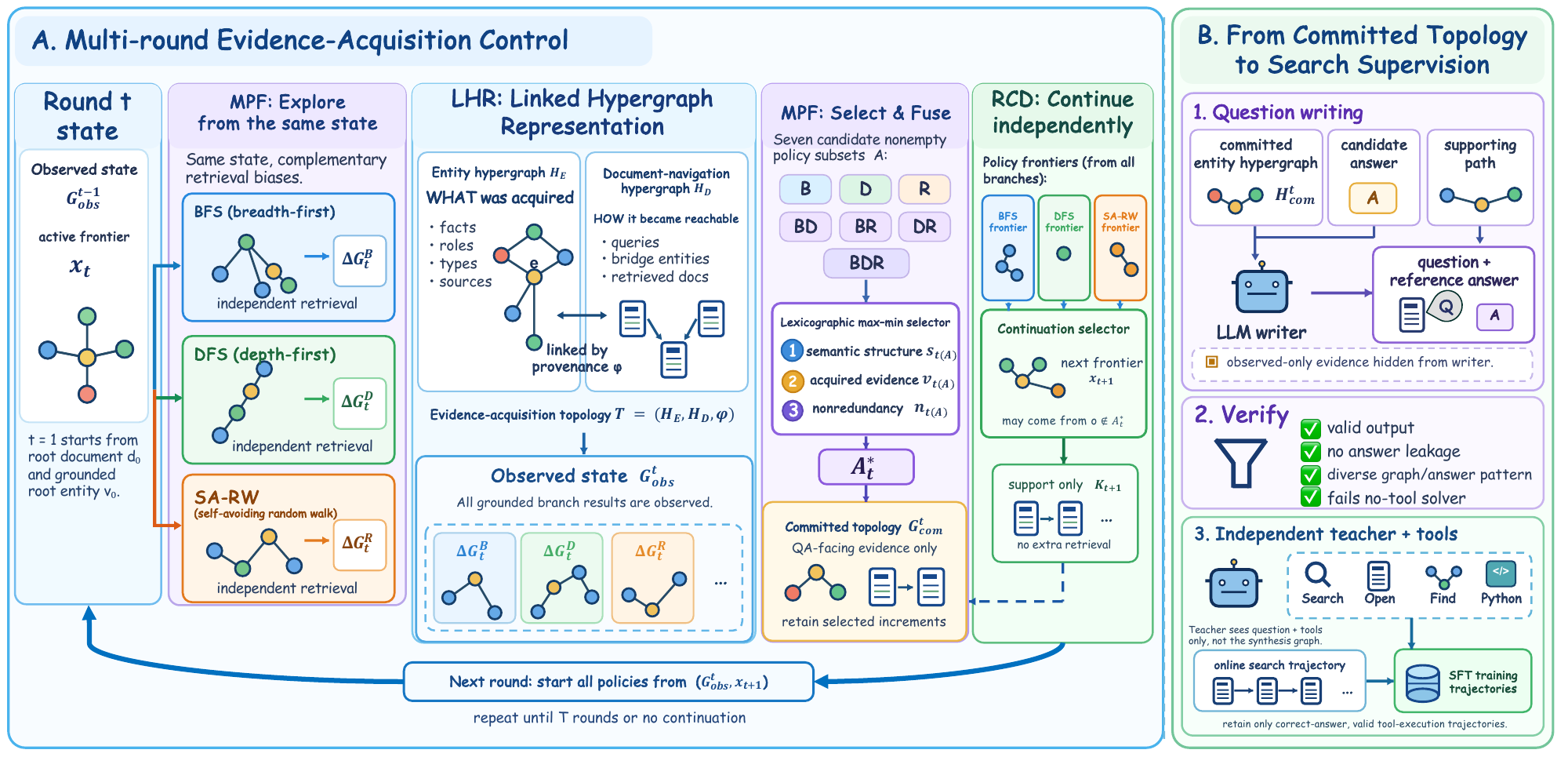}
    \caption{The \method construction and supervision pipeline. (A) LHR records
    linked entity and document-navigation hypergraphs from complementary policy
    expansions; MPF selects and fuses committed evidence, while RCD chooses the
    continuation frontier independently. (B) The writer receives committed
    entity evidence, and the trajectory teacher receives only the resulting
    question and registered tools.}
    \label{fig:method-overview}
\end{figure*}

Figure~\ref{fig:method-overview} presents the \method pipeline. Given a root
document $d_0$ and a root entity $v_0$ grounded in it, \method extracts grounded facts and related entities,
queries the target corpus for documents about those entities, and repeats this
process with newly discovered entities. Three core modules control this process:
Linked Hypergraph Representation (LHR), Multi-Policy Fusion (MPF), and
Retention--Continuation Decoupling (RCD). LHR records the acquired facts,
documents, and acquisition actions. MPF compares the evidence acquired by multiple
search policies, selects a policy subset with a max--min objective, and fuses its
evidence into the committed state. RCD independently
chooses the continuation entity for the next round.

After the final round, the writer generates a question and reference
answer from the evidence accumulated in the committed entity hypergraph. The generated
question is checked for answer leakage and no-tool answerability. A trajectory
teacher solves each question that passes these checks with search tools, and
the retained teacher trajectories are used to train the student agent through SFT.

\subsection{Linked Hypergraph Representation (LHR)}
\label{sec:evidence-representation}

LHR represents the information acquired during search with two linked
hypergraphs. The ordinary-graph representation uses a pairwise entity projection that splits a fact such as ``A and B
co-founded C'' into separate A--C and B--C edges and does not represent the
acquisition action that exposed the fact. LHR instead stores grounded facts in
an entity hypergraph and acquisition actions in a document-navigation hypergraph.

\paragraph{Entity hypergraph.}
For every visited document, the extractor represents each grounded fact as
\begin{equation}
e=\left(p,\{(v_i,\rho_i,\tau_i)\}_{i=1}^{a}\right),
\label{eq:semantic-fact}
\end{equation}
where $p$ is the predicate and $(v_i,\rho_i,\tau_i)$ gives the identity, role,
and type of participant $i$. The
entity hypergraph $\HE=(V_{\Entity},E_{\Entity})$ stores entities as nodes and
facts as hyperedges. Unlike a binary edge ($a=2$), a hyperedge keeps all
participants and their roles in one fact.

\paragraph{Document-navigation hypergraph.}
When \method expands an entity $v$ found in source document $d_s$, it issues query
$q_v$ and retrieves documents $D_v=\{d_1,\ldots,d_m\}$. We record this
acquisition action as
\begin{equation}
g=(d_s,q_v,v,D_v).
\label{eq:navigation-action}
\end{equation}
The document-navigation hypergraph $\HD=(V_{\Document},E_{\Document})$ stores
documents as nodes and each action $g$ as a hyperedge from $d_s$ to the
retrieved documents in $D_v$. \method extracts
facts only from a result whose normalized title matches $v$,
preventing evidence from unrelated or namesake entities from entering $\HE$.
Source-document identifiers on facts and bridge-entity identifiers on actions
link the two hypergraphs. Together with these provenance
links, the linked hypergraphs form an \emph{evidence-acquisition topology}: the
entity view records what was acquired, while the document-navigation view
records how it became reachable. Appendix~\ref{app:qualitative-trace} provides
an example. This separation prevents relational complexity from being conflated
with acquisition breadth. Under a fixed branch trace, preserving native
$n$-ary facts should retain higher-order structure at the same document count.

\paragraph{A parameterized constructor family.}
We write an acquisition-controlled constructor as
\begin{equation}
\operatorname{ACTS}(\varrho,\Ops,\mathfrak A,\mathbf b,\mathsf{Cont}),
\label{eq:acts-family}
\end{equation}
where $\varrho$ specifies the evidence representation, $\Ops$ the search
policies, $\mathfrak A\subseteq2^{\Ops}\setminus\{\emptyset\}$ the admissible
policy subsets, $\mathbf b$ their policy expansion budgets, and $\mathsf{Cont}$ the
continuation rule. Restricting $\Ops$ to SA-RW gives ordinary-graph or
hypergraph SA-RW according to $\varrho$; setting
$\mathfrak A=\{\Ops\}$ commits all policy branches. Full \method uses the
linked hypergraphs, all nonempty policy subsets of BFS, DFS, and SA-RW, and a
separate continuation rule.

\subsection{Multi-Policy Fusion (MPF)}
\label{sec:acquisition}
\label{sec:retention}

Each construction starts from a root $r=(d_0,v_0)$, where $d_0$ is a document
in the KILT Wikipedia corpus~\citep{petroni2021kilt} and $v_0$ is an entity
grounded in $d_0$. Before the
first of at most $T$ construction rounds, \method extracts facts from $d_0$. These
facts initialize the observed state
$\mathcal G_0^{\Obs}=(\HEt{0}{\Obs},\HDt{0}{\Obs})$, and their non-root
entities provide the first search candidates.

\paragraph{Multi-policy exploration.}
At round $t$, BFS, DFS, and SA-RW each perform at most $H$ policy expansion
steps, producing three branch traces. BFS favors broader coverage, DFS
follows deeper paths, and SA-RW explores unvisited entities
stochastically. The root entity is active in the first round, and candidates
extracted from $d_0$ initialize the three policy frontiers; thereafter, the
preceding round's continuation entity becomes the shared active entity. The
policies share the same input but execute independently
within the round.

For each policy $o\in\Ops$, let
\begin{equation}
\Delta\mathcal G_t^o=(\dHEt{t}{o},\dHDt{t}{o})
\label{eq:branch-increment}
\end{equation}
denote the content acquired for the entity and document-navigation hypergraphs
in round $t$.
After the three branches finish, \method adds all three branch increments to the
observed state:
\begin{equation}
\mathcal G_t^{\Obs}
=\mathcal G_{t-1}^{\Obs}
 \cup\bigcup_{o\in\Ops}\Delta\mathcal G_t^o.
\label{eq:observed-update}
\end{equation}
The observed state retains all acquired information for subsequent search, but
not all of it is used to generate the question.

\paragraph{Max--min selection.}
A fixed policy can miss evidence exposed by another policy, whereas taking the
union of all three branches can introduce redundant facts and documents. MPF
therefore considers seven candidate policy subsets: each singleton, each pair,
and the set of all three policies. Let
$A\subseteq\Ops$ denote one such subset. For each branch, \method derives four
feature sets from its branch trace: relation patterns $Z_{\mathrm{sch},t}^o$, grounded
entity--role instances $Z_{\mathrm{con},t}^o$, evidence documents
$Z_{\mathrm{doc},t}^o$, and grounded facts $Z_{\mathrm{fact},t}^o$. Their exact
construction is given in Appendix~\ref{app:method-details}.

Let $Z_{k,t}(A)=\bigcup_{o\in A}Z_{k,t}^o$. For each channel
$k\in\{\mathrm{sch},\mathrm{con},\mathrm{doc},\mathrm{fact}\}$, \method balances
coverage of the full round with efficiency within the selected policy branches:
\begin{equation}
r_{k,t}(A)=\frac{1}{2}\left(
\frac{|Z_{k,t}(A)|}{|Z_{k,t}(\Ops)|}
+\frac{|Z_{k,t}(A)|}{\sum_{o\in A}|Z_{k,t}^o|}
\right),
\label{eq:channel-value}
\end{equation}
where a ratio with a zero denominator is zero. The first term rewards retained
information; the second decreases with cross-branch duplication.

Let $\ell_t^o$ be the realized depth of branch $o$ and
$h_t(A)=\min\{\max_{o\in A}\ell_t^o/H,1\}$. The semantic, evidence, and
nonredundancy scores are
\begin{align}
s_t(A)&=\tfrac13\left(
h_t(A)+r_{\mathrm{sch},t}(A)+r_{\mathrm{con},t}(A)\right),
\label{eq:semantic-value}\\
v_t(A)&=\tfrac12\left(
r_{\mathrm{doc},t}(A)+r_{\mathrm{fact},t}(A)\right),
\label{eq:evidence-value}\\
n_t(A)&=\tfrac14\sum_{k\in
\{\mathrm{sch},\mathrm{con},\mathrm{doc},\mathrm{fact}\}}
\frac{|Z_{k,t}(A)|}{\sum_{o\in A}|Z_{k,t}^o|}.
\label{eq:aggregate-nonredundancy}
\end{align}
MPF selects the retained policy subset with
\begin{equation}
A_t^*=\lexmax_{\emptyset\ne A\subseteq\Ops}
\left(
\min\{s_t(A),v_t(A)\},
\frac{s_t(A)+v_t(A)}{2},
n_t(A),
-|A|
\right).
\label{eq:retention-objective}
\end{equation}
The objective first balances semantic structure and acquired evidence, then
favors higher mean quality, lower duplication, and fewer branches. Its
properties are analyzed in Appendix~\ref{app:method-details}.
Accordingly, the selector should favor multi-policy subsets when branches
contribute complementary evidence and smaller subsets as their evidence
overlaps.

Given $A_t^*$, MPF's fusion operator returns
$\Phi_t=\bigcup_{o\in A_t^*}\Delta\mathcal G_t^o$.
It updates the committed state, initialized by
$\mathcal G_0^{\Com}=\mathcal G_0^{\Obs}$:
\begin{equation}
\mathcal G_t^{\Com}
=\mathcal G_{t-1}^{\Com}
 \cup\mathcal K_t
 \cup\Phi_t,
\qquad \mathcal K_1=\emptyset,
\label{eq:committed-update}
\end{equation}
where $\mathcal K_t$ contains all recorded support for the active
entity from which round $t$ starts. Only content from the committed entity
hypergraph is exposed to the writer.

\subsection{Retention--Continuation Decoupling (RCD)}
\label{sec:continuation}

The evidence best suited to question writing need not contain the most promising
frontier for continued acquisition. RCD therefore chooses continuation
separately from retention. Each policy exposes a frontier of unexpanded entities.
Among policies with nonempty frontiers, RCD first prefers a continuation entity outside the
committed entity hypergraph.
Remaining ties are resolved by frontier novelty and width, realized depth, and
the singleton bottleneck score. We write this deterministic choice as
\begin{equation}
o_t^*=\lexmax_{o\in\Ops}\mathbf c_t^o,
\qquad
x_{t+1}=\operatorname{next}(o_t^*),
\label{eq:continuation-summary}
\end{equation}
where the exact priority vector $\mathbf c_t^o$ is defined in
Appendix~\ref{app:method-details}. Search stops if every policy frontier is
empty.

The selected continuation entity can come from a branch outside $A_t^*$. Rather than
committing that branch in full, \method adds only the support already recorded
along the path to $x_{t+1}$:
\begin{equation}
\mathcal K_{t+1}
=\operatorname{Supp}_{\Obs}(x_{t+1})
 \setminus\mathcal G_t^{\Com}.
\label{eq:continuation-support}
\end{equation}
This requires no additional retrieval and keeps the committed state connected
to the root
(Proposition~\ref{prop:committed-invariant}). The next round starts all
policies from the same $\mathcal G_t^{\Obs}$ and $x_{t+1}$.
In this way, construction can explore beyond the retained policy subset while
keeping the writer's evidence grounded and connected.

\method stops after $T$ rounds or when no continuation entity is available. The full
configuration uses $H=3$ and $T=3$, for at most $3HT=27$ policy expansion
steps. Appendix Figure~\ref{fig:algorithm} summarizes the complete procedure.

\subsection{Question writing and teacher rollout}
\label{sec:pipeline}

After the final round, \method selects a grounded non-root entity as the candidate
answer. The writer receives only the committed entity hypergraph, the
candidate answer, and its construction path. It produces a question and reference
answer.

Deterministic checks remove malformed outputs and questions that reveal the
answer. A diversity filter limits repeated graph and answer patterns, and a
solver without tools removes questions answerable from parametric knowledge
alone. The trajectory teacher then receives the surviving question and registered
tools, but not the construction-time hypergraphs. Judged-correct teacher
trajectories with valid tool execution are retained for supervised fine-tuning.
Figure~\ref{fig:method-overview} summarizes this information flow;
Appendix~\ref{app:generation-contract} specifies model roles and information
access.

\section{Experiments}
\label{sec:experiments}

\subsection{Benchmarks and evaluation protocol}

We evaluate the complete 1,266-question BrowseComp (BC) test set
\citep{wei2025browsecomp}, the 100-question xBench-DeepSearch-2510 (xBench-2510) set
\citep{chen2025xbench}, the 111-question SEAL-0 set
\citep{pham2025sealqa}, and the 2,158-question HLE-Text set
\citep{phan2026hle}. Each evaluation provides online search, page opening,
in-page finding, and sandboxed computation. We actively monitor for potential
benchmark contamination and block access to identified sources at the
infrastructure level; all ReAct and \method results use this protocol. GPT-5.5 judges answer equivalence
over each complete benchmark denominator. Appendix~\ref{app:benchmark-protocol}
gives the evaluation protocols. The matched \method--QUEST comparison uses the
130-question BrowseComp subset from QUEST and a larger 200-question
diagnostic set; the six-arm construction ablation uses the same fixed 130-question
split across all arms.

\subsection{End-to-end transfer across students and benchmarks}

We train Qwen3-30B-A3B-Thinking-2507 (Qwen3-30B), Qwen3.8-27B, and
Qwen3.5-35B-A3B (Qwen3.5-35B) on the same 11,651 curated Kimi-K3
trajectories generated from \method questions (564,364 structured tool calls;
48.44 per trajectory). We additionally report a 16,792-trajectory
multi-teacher Qwen3-30B recipe marked with $\star$.
Appendix~\ref{app:pipeline-specifications} documents the recipes,
multi-teacher composition, and curation criteria.

Table~\ref{tab:benchmark-results} compares representative full-benchmark
systems, including SFT-only agents, broader post-training pipelines, and
proprietary reference systems.

\begin{table*}[t]
\centering
\caption{Full-benchmark online search-agent accuracy (\%). Published rows use
their reported inference policies; ReAct and \method use our anti-contamination
protocol. Slashes: without/with context management; MT: mid-training; HLE:
HLE-Text; --: unreported; $\star$: multi-teacher Qwen3
(Appendix~\ref{app:qwen3-teacher-mixture}).}
\label{tab:benchmark-results}
\scriptsize
\setlength{\tabcolsep}{1.8pt}
\renewcommand{\arraystretch}{0.96}
\begin{tabular*}{\textwidth}{@{\extracolsep{\fill}}L{0.26\textwidth}L{0.125\textwidth}L{0.115\textwidth}C{0.075\textwidth}C{0.075\textwidth}C{0.095\textwidth}C{0.075\textwidth}C{0.075\textwidth}@{}}
\toprule
Method & Base & Training & SFT data & BC & xBench-2510 & SEAL-0 & HLE \\
\midrule
\multicolumn{8}{@{}l}{\textit{Proprietary agents and models}} \\
OpenAI Deep Research & Proprietary & -- & -- & 51.5 & -- & -- & 26.6 \\
GPT-5 & Proprietary & -- & -- & 54.9 & 75.0 & 51.4 & 35.2 \\
Gemini 3 Pro & Proprietary & -- & -- & 59.2 & 53.0 & 45.5 & 46.9 \\
Claude Opus 4.5 & Proprietary & -- & -- & 67.8 & -- & 47.7 & 43.2 \\
Claude 4 Sonnet & Proprietary & -- & -- & 12.2 & 35.0 & -- & -- \\
\midrule
\multicolumn{8}{@{}l}{\textit{Open models and search agents}} \\
DeepDive-32B~\citep{lu2025deepdive} & QwQ-32B & SFT + RL & 858 & 15.3 & -- & -- & -- \\
LightThinker++ vanilla~\citep{zhu2026lightthinker} & Qwen3-30B & SFT & 6,625 & 16.0 & 38.3 & -- & -- \\
LightThinker++~\citep{zhu2026lightthinker} & Qwen3-30B & SFT & 3,677 & 18.1 & 44.0 & -- & -- \\
WebSailor-V2~\citep{li2025websailorv2} & Qwen3-30B & SFT + RL & -- & 35.3 & -- & -- & 30.6 \\
WebResearcher~\citep{qiao2025webresearcher} & Qwen3-30B & SFT + RL & -- & 37.3/51.7 & -- & -- & 28.8/36.7 \\
OpenResearcher~\citep{li2026openresearcher} & Nemotron-30B & SFT & 55K & 26.3 & -- & -- & 19.6 \\
QUEST-30B~\citep{xie2026quest} & Qwen3-30B & MT + SFT + RL & 23.9K & 37.0 & -- & -- & 24.6 \\
Tongyi-DeepResearch~\citep{tongyi2025deepresearch} & Qwen3-30B & MT + SFT + RL & -- & 43.4 & 55.0 & 45.8 & 32.9 \\
REDSearcher~\citep{chu2026redsearcher} & Qwen3-30B & MT + SFT + RL & 10K & 42.1/57.4 & -- & -- & 34.3 \\
FORT-Searcher~\citep{deng2026fortsearcher} & Qwen3-30B & SFT & -- & 55.9/72.2 & 54.1/57.2 & 43.7/46.0 & -- \\
MiroThinker-1.7-mini~\citep{miromind2026mirothinker} & Qwen3-30B & MT + SFT + DPO + RL & -- & 67.9 & 57.2 & 48.2 & 36.4 \\
SearchArt~\citep{mei2026searchart} & Qwen3.5-27B & SFT + RL & -- & 70.06 & -- & -- & -- \\
QUEST-35B~\citep{xie2026quest} & Qwen3.5-35B & MT + SFT + RL & 23.9K & 45.5/64.6 & -- & -- & 37.2 \\
\midrule
\multicolumn{8}{@{}l}{\textit{ReAct baselines under anti-contamination evaluation}} \\
ReAct~\citep{yao2022react} & Qwen3-30B & -- & -- & 2.61 & 5.00 & 7.21 & 9.27 \\
ReAct~\citep{yao2022react} & Qwen3.5-35B & -- & -- & 40.92 & 49.00 & 39.64 & 30.72 \\
ReAct~\citep{yao2022react} & Qwen3.8-27B & -- & -- & 49.05 & 61.00 & 50.45 & 47.78 \\
\midrule
\multicolumn{8}{@{}l}{\textbf{\method under anti-contamination evaluation (SFT only)}} \\
\method & Qwen3-30B & SFT & 11,651 & 43.76 & 39.00 & 31.53 & 26.83 \\
\method & Qwen3-30B & SFT & 16,792$^{\star}$ & 50.47 & 45.00 & 33.33 & 32.48 \\
\method & Qwen3.5-35B & SFT & 11,651 & 61.45 & 56.00 & 48.65 & 47.36 \\
\textbf{\method} & \textbf{Qwen3.8-27B} & \textbf{SFT} & \textbf{11,651} & \textbf{67.61} & \textbf{67.00} & \textbf{58.56} & \textbf{52.13} \\
\bottomrule
\end{tabular*}
\end{table*}

Under anti-contamination evaluation, the same 11,651-trajectory training set
improves every matched ReAct baseline on all four benchmarks. The gains are not
merely inherited from strong backbones: on BrowseComp, Qwen3 rises from 2.61\%
to 43.76\%, while Qwen3.5 and Qwen3.8 gain 20.53 and 18.56 points over their
respective bases. Qwen3.8 translates this supervision into the strongest
performance among the \method students, remaining competitive with systems that use broader
post-training while relying on SFT alone. For Qwen3, the broader
16,792-trajectory multi-teacher recipe improves all four benchmarks over the
11,651-trajectory recipe. These complementary results show both substantial
learning gains from weaker starting points and strong transfer as student
capability increases.

\subsection{How construction choices shape acquisition and learning}
\label{sec:matched-ablation}

The six-arm construction ablation connects construction choices to trajectory
behavior and downstream SFT. All arms share 640 root pairs $r=(d_0,v_0)$, the
KILT snapshot~\citep{petroni2021kilt}, $H=3,T=3$, and the same generation
settings. We analyze 1,800 complete trajectories per arm and train each student
on 2,000 judged-correct trajectories under the same SFT protocol and BC-130
split. The ordinary-graph/hypergraph pair isolates representation; the
multi-policy arms compare retention and fusion rules; and the size-matched
random control matches the full selector's subset cardinality.

\begin{table*}[!htbp]
\centering
\caption{Six-arm construction ablation; metric definitions and denominators
appear in Appendix~\ref{app:ablation-measurements}.}
\label{tab:ablation}
\scriptsize
\setlength{\tabcolsep}{2.0pt}
\renewcommand{\arraystretch}{1.02}
\begin{tabular*}{\textwidth}{@{\extracolsep{\fill}}lccccccccc@{}}
\toprule
& \multicolumn{3}{c}{Construction design}
& \multicolumn{5}{c}{Trajectory diagnostics}
& \multicolumn{1}{c}{Downstream} \\
\cmidrule(lr){2-4}\cmidrule(lr){5-9}\cmidrule(l){10-10}
Arm & Entity repr. & Policies & \shortstack{Retention/\\fusion}
  & \shortstack{Tool-\\required} & \shortstack{Teacher\\solve} & Calls
  & Sources & TW $\geq4$ & BC-130 \\
\midrule
Ordinary-graph SA-RW & Pairwise & SA-RW & Single
  & 32.12 & \textbf{77.06} & 27.47 & 4.50 & 0.00 & 36.15 \\
Hypergraph SA-RW & Hypergraph & SA-RW & Single
  & 31.80 & 76.22 & 28.71 & 4.63 & 31.34 & 37.69 \\
All-branch union & Hypergraph & BFS/DFS/SA-RW & Commit all
  & \textbf{34.59} & 69.39 & 31.10 & \textbf{10.76} & \textbf{58.69} & 41.54 \\
Entity-only selector & Hypergraph & BFS/DFS/SA-RW & Entity max--min
  & 34.51 & 69.56 & 30.69 & 9.34 & 54.47 & 43.08 \\
Size-matched random & Hypergraph & BFS/DFS/SA-RW & Random-$k$
  & 33.77 & 69.33 & 30.04 & 9.82 & 52.24 & 42.31 \\
\textbf{\method (full)} & Hypergraph & BFS/DFS/SA-RW & Entity+doc. max--min
  & 33.28 & 70.17 & \textbf{31.60}
  & 9.69 & 57.01 & \textbf{45.38} \\
\bottomrule
\end{tabular*}
\end{table*}

Multi-policy construction increases mean evidence sources from 4.50--4.63 to
9.34--10.76, with teacher solve rates of 69--70\%. Holding the SA-RW branch trace
fixed, replacing the ordinary-graph representation with the entity hypergraph changes the fraction
with treewidth $\geq4$ from 0.00\% to 31.34\%, while other metrics remain close.
Among the multi-policy variants, full \method has the highest teacher solve
rate and call count. Compared with the entity-only selector, incorporating
document evidence yields 9.69 versus 9.34 sources and 57.01\% versus 54.47\%
with treewidth $\geq4$. On BC-130, hypergraph SA-RW improves over
ordinary-graph SA-RW, every multi-policy variant improves over both
single-policy controls, and full \method performs best at 45.38\%.
All-branch union yields the broadest raw source set, yet full \method gains
3.84 BC-130 points while committing 1.07 fewer sources, showing that selective
complementarity matters more than unfiltered breadth.

\subsection{Matched comparison with QUEST}
\label{sec:quest-comparison}

We compare similarly sized Kimi-K3 trajectory sets from \method and
QUEST~\citep{xie2026quest} under identical tools, six-epoch Qwen3.8-27B SFT,
and evaluation; Appendix Table~\ref{tab:quest-contract} gives the full configuration.

At comparable training-set sizes, the \method-trained student exceeds QUEST by
8.46 points on its BC-130 split and by 13.5 points on the larger BC-200
diagnostic. The \method set also contains 1.79$\times$ as many tool calls,
showing that richer acquisition supervision transfers beyond QUEST's original split.

\FloatBarrier

\begingroup
\setlength{\intextsep}{2pt}
\setlength{\abovecaptionskip}{2pt}
\begin{table}[!htbp]
\centering
\caption{Matched \method--QUEST comparison on QUEST BC-130 and BC-200.}
\label{tab:quest-comparison}
\small
\begin{tabular}{lrrrrr}
\toprule
Training recipe & SFT trajectories & Tool calls & Epochs & QUEST BC-130 & BC-200 diagnostic \\
\midrule
\method (ours) & 4,670 & 243,613 & 6 & 89/130 (68.46\%) & 130/200 (65.00\%) \\
QUEST & 4,516 & 135,898 & 6 & 78/130 (60.00\%) & 103/200 (51.50\%) \\
\bottomrule
\end{tabular}
\end{table}
\endgroup
\FloatBarrier

\subsection{Fusion adapts to branch redundancy across rounds}
\label{sec:selector-behavior}

To test whether MPF adapts as branches converge, we track its retained subsets
and cross-branch overlap across 17,734 construction decisions with complete
scores for all seven candidate policy subsets.

\begingroup
\setlength{\intextsep}{2pt}
\setlength{\abovecaptionskip}{2pt}
\begin{table}[!htbp]
\centering
\caption{SFT-weighted MPF statistics by round
(\%; $N=6{,}776/6{,}623/4{,}335$).}
\label{tab:selector-distribution}
\scriptsize
\setlength{\tabcolsep}{6pt}
\renewcommand{\arraystretch}{0.90}
\begin{tabular}{lrrrr}
\toprule
Selector statistic & Round 1 & Round 2 & Round 3 & Overall \\
\midrule
BFS & 14.30 & 51.50 & 47.43 & 36.29 \\
DFS & 9.58 & 16.25 & 19.10 & 14.40 \\
SA-RW & 5.11 & 12.70 & 14.09 & 10.14 \\
\midrule
BFS+DFS & 10.80 & 0.27 & 0.09 & 4.25 \\
BFS+SA-RW & 14.79 & 8.61 & 8.26 & 10.88 \\
DFS+SA-RW & 32.97 & 9.72 & 9.90 & 18.65 \\
BFS+DFS+SA-RW & 12.46 & 0.95 & 1.13 & 5.39 \\
\midrule
Any multi-policy subset & 71.02 & 19.55 & 19.38 & 39.17 \\
Mean cross-branch overlap & 40.00 & 57.49 & 56.94 & 50.67 \\
\bottomrule
\end{tabular}
\end{table}
\endgroup

Mean cross-branch overlap across the selector's four feature channels rises from 40.00\% in
round 1 to 57.49\% in round 2, while singleton retention
rises from 28.98\% to 80.45\%. Among constructions reaching both adjacent
rounds, overlap increases by 17.92 points from round 1 to 2 and by 4.18 points
from round 2 to 3. Correspondingly, multi-policy retention falls from 71.02\%
to 19.55\% and 19.38\%, consistent with the selector's coverage and
nonredundancy terms. Evidence retention and continuation selection
serve different purposes: RCD selects a continuation policy outside the retained policy subset in
4,027/10,958 transitions (36.75\%). Definitions, channel-level
results, and unique-construction sensitivity appear in
Appendix~\ref{app:selector-sensitivity}.

\subsection{Construction paths reappear in teacher search}
\label{sec:topology-fidelity}

The central link is whether a construction path remains reflected in
the question and in the search behavior of a solver that never sees the
construction-time hypergraphs.
We link all 11,651 curated trajectories to their source constructions, remove the answer
node and its source documents, and compare each pair with two
mismatched-construction controls that preserve the question and trajectory while
replacing the associated construction. The final questions represent 62.78\% of
their non-answer path nodes, and 82.52\% represent at least two. From the question
alone, the Kimi-K3 trajectory teacher searches 51.04\% of the construction bridge
terms and recovers 59.95\% of the non-answer path nodes; all corresponding
controls are below 1\%. Evidence from the construction paths is
therefore reflected in both the written tasks and teacher search.
Appendix~\ref{app:topology-fidelity} gives the full metrics, controls, and
matching rules.

\section{Conclusion}
\label{sec:conclusion}

Semantic complexity does not determine what a search agent must retrieve.
\method addresses this search-demand gap by constructing an evidence-acquisition
topology before question writing. It records both grounded evidence and how that
evidence became reachable, compares alternative construction paths before deciding
what enters the question, and continues construction from promising frontiers
beyond the committed evidence. The six-arm construction ablation shows that these choices
preserve higher-order structure, broaden evidence-source coverage, and adapt retention to
cross-branch redundancy. Large-scale analyses further show that the
construction paths reappear in both final questions and teacher trajectories. With
SFT alone, the resulting supervision transfers across three student backbones
and four online-search benchmarks; under anti-contamination evaluation,
Qwen3.8-27B reaches 67.61\% on BrowseComp. These results establish evidence
acquisition as a controllable and useful object for search-task synthesis.

\section*{AI Use Statement}
We used generative AI tools only in a limited, ancillary manner for minor
language polishing and preliminary figure drafts. All references were
independently reviewed and verified by the authors. The authors revised and
finalized all AI-assisted material and take full responsibility for the final
manuscript.

\section*{Reproducibility Statement}
The appendix specifies the method definitions, model roles, data
provenance, curation thresholds, training recipes, benchmark protocols, and
metric denominators. Per-example provenance records connect root pairs, acquisition actions,
observed and committed states, writer inputs, filter decisions, teacher trajectories, judgments, and
SFT membership. We will release the code, configurations, and auditable data
artifacts needed to reproduce the reported analyses.

\bibliography{references}

@misc{wei2025browsecomp,
      title={BrowseComp: A Simple Yet Challenging Benchmark for Browsing Agents}, 
      author={Jason Wei and Zhiqing Sun and Spencer Papay and Scott McKinney and Jeffrey Han and Isa Fulford and Hyung Won Chung and Alex Tachard Passos and William Fedus and Amelia Glaese},
      year={2025},
      eprint={2504.12516},
      archivePrefix={arXiv},
      primaryClass={cs.CL},
      url={https://arxiv.org/abs/2504.12516}, 
}

@misc{lu2025deepdive,
      title={DeepDive: Advancing Deep Search Agents with Knowledge Graphs and Multi-Turn RL}, 
      author={Rui Lu and Zhenyu Hou and Zihan Wang and Hanchen Zhang and Xiao Liu and Yujiang Li and Shi Feng and Jie Tang and Yuxiao Dong},
      year={2025},
      eprint={2509.10446},
      archivePrefix={arXiv},
      primaryClass={cs.CL},
      url={https://arxiv.org/abs/2509.10446}, 
}

@misc{chu2026redsearcher,
      title={REDSearcher: A Scalable and Cost-Efficient Framework for Long-Horizon Search Agents}, 
      author={Zheng Chu and Xiao Wang and Jack Hong and Huiming Fan and Yuqi Huang and Yue Yang and Guohai Xu and Chenxiao Zhao and Cheng Xiang and Shengchao Hu and Dongdong Kuang and Ming Liu and Bing Qin and Xing Yu},
      year={2026},
      eprint={2602.14234},
      archivePrefix={arXiv},
      primaryClass={cs.AI},
      url={https://arxiv.org/abs/2602.14234}, 
}

@misc{du2026openseeker,
      title={OpenSeeker: Democratizing Frontier Search Agents by Fully Open-Sourcing Training Data}, 
      author={Yuwen Du and Rui Ye and Shuo Tang and Xinyu Zhu and Yijun Lu and Yuzhu Cai and Siheng Chen},
      year={2026},
      eprint={2603.15594},
      archivePrefix={arXiv},
      primaryClass={cs.AI},
      url={https://arxiv.org/abs/2603.15594}, 
}

@misc{du2026openseekerv2,
      title={OpenSeeker-v2: Pushing the Limits of Search Agents with Informative and High-Difficulty Trajectories}, 
      author={Yuwen Du and Rui Ye and Shuo Tang and Keduan Huang and Xinyu Zhu and Yuzhu Cai and Siheng Chen},
      year={2026},
      eprint={2605.04036},
      archivePrefix={arXiv},
      primaryClass={cs.AI},
      url={https://arxiv.org/abs/2605.04036}, 
}

@inproceedings{petroni2021kilt,
    title = "{KILT}: a Benchmark for Knowledge Intensive Language Tasks",
    author = {Petroni, Fabio  and
      Piktus, Aleksandra  and
      Fan, Angela  and
      Lewis, Patrick  and
      Yazdani, Majid  and
      De Cao, Nicola  and
      Thorne, James  and
      Jernite, Yacine  and
      Karpukhin, Vladimir  and
      Maillard, Jean  and
      Plachouras, Vassilis  and
      Rockt{\"a}schel, Tim  and
      Riedel, Sebastian},
    booktitle = "Proceedings of the 2021 Conference of the North American Chapter of the Association for Computational Linguistics: Human Language Technologies",
    month = jun,
    year = "2021",
    address = "Online",
    publisher = "Association for Computational Linguistics",
    url = "https://aclanthology.org/2021.naacl-main.200/",
    doi = "10.18653/v1/2021.naacl-main.200",
    pages = "2523--2544",
}

@misc{wu2025webdancer,
      title={WebDancer: Towards Autonomous Information Seeking Agency}, 
      author={Jialong Wu and Baixuan Li and Runnan Fang and Wenbiao Yin and Liwen Zhang and Zhengwei Tao and Dingchu Zhang and Zekun Xi and Gang Fu and Yong Jiang and Pengjun Xie and Fei Huang and Jingren Zhou},
      year={2025},
      eprint={2505.22648},
      archivePrefix={arXiv},
      primaryClass={cs.CL},
      url={https://arxiv.org/abs/2505.22648}, 
}

@misc{li2025websailor,
      title={WebSailor: Navigating Super-human Reasoning for Web Agent}, 
      author={Kuan Li and Zhongwang Zhang and Huifeng Yin and Liwen Zhang and Litu Ou and Jialong Wu and Wenbiao Yin and Baixuan Li and Zhengwei Tao and Xinyu Wang and Weizhou Shen and Junkai Zhang and Dingchu Zhang and Xixi Wu and Yong Jiang and Ming Yan and Pengjun Xie and Fei Huang and Jingren Zhou},
      year={2025},
      eprint={2507.02592},
      archivePrefix={arXiv},
      primaryClass={cs.CL},
      url={https://arxiv.org/abs/2507.02592}, 
}

@misc{li2025websailorv2,
      title={WebSailor-V2: Bridging the Chasm to Proprietary Agents via Synthetic Data and Scalable Reinforcement Learning}, 
      author={Kuan Li and Zhongwang Zhang and Huifeng Yin and Rui Ye and Yida Zhao and Liwen Zhang and Litu Ou and Dingchu Zhang and Xixi Wu and Jialong Wu and Xinyu Wang and Zile Qiao and Zhen Zhang and Yong Jiang and Pengjun Xie and Fei Huang and Jingren Zhou},
      year={2025},
      eprint={2509.13305},
      archivePrefix={arXiv},
      primaryClass={cs.LG},
      url={https://arxiv.org/abs/2509.13305}, 
}

@misc{tao2025webshaper,
      title={WebShaper: Agentically Data Synthesizing via Information-Seeking Formalization}, 
      author={Zhengwei Tao and Jialong Wu and Wenbiao Yin and Junkai Zhang and Baixuan Li and Haiyang Shen and Kuan Li and Liwen Zhang and Xinyu Wang and Yong Jiang and Pengjun Xie and Fei Huang and Jingren Zhou},
      year={2025},
      eprint={2507.15061},
      archivePrefix={arXiv},
      primaryClass={cs.CL},
      url={https://arxiv.org/abs/2507.15061}, 
}

@misc{liu2025webexplorer,
      title={WebExplorer: Explore and Evolve for Training Long-Horizon Web Agents}, 
      author={Junteng Liu and Yunji Li and Chi Zhang and Jingyang Li and Aili Chen and Ke Ji and Weiyu Cheng and Zijia Wu and Chengyu Du and Qidi Xu and Jiayuan Song and Zhengmao Zhu and Wenhu Chen and Pengyu Zhao and Junxian He},
      year={2025},
      eprint={2509.06501},
      archivePrefix={arXiv},
      primaryClass={cs.CL},
      url={https://arxiv.org/abs/2509.06501}, 
}

@misc{deng2026fortsearcher,
      title={FORT-Searcher: Synthesizing Shortcut-Resistant Search Tasks for Training Deep Search Agents}, 
      author={Jia Deng and Yimeng Chen and Xiaoqing Xiang and Ziyang Zeng and Shuo Tang and Wayne Xin Zhao and Feng Chang and Chuan Hao and Yuan Wei and Ran Tao and Bryan Dai and Ji-Rong Wen},
      year={2026},
      eprint={2606.12087},
      archivePrefix={arXiv},
      primaryClass={cs.CL},
      url={https://arxiv.org/abs/2606.12087}, 
}

@misc{mei2026searchart,
  title={SearchArt: Training Long-Horizon Search Agent with Scalable Synthetic and Verified Task},
  author={Lang Mei and Xiaohan Yu and Chong Chen and Liyan Liu and Xiangnan Chen and Jinchao Ma and Chao Feng and Li Huang and Siyu Mo and Sichen Kang and Yunkun Xu and Zhihan Yang and Zhujun Xue and Jingren Zhang and Qing He and Yingdi Huang and Hao Jiang and Ziao Ma and Zewei Pan and Minhao Sun and Zhuo Tao and Jinzhao Xiao and Gangtao Xin and Huanyao Zhang and Wenjian Zhang and Jiangshan Zhang and Guojie Zhu and Fangzhou Zou and Jiaxin Mao and Wentao Zhang},
  year={2026},
  eprint={2607.24850},
  archivePrefix={arXiv},
  primaryClass={cs.IR},
  url={https://arxiv.org/abs/2607.24850}
}

@misc{chen2026evigraph,
  title={EviGraph: Towards Verifiable Evidence Construction for Information-Seeking Agents},
  author={Jiashun Chen and Yirong Mao and Wenhui Que},
  year={2026},
  eprint={2608.24667},
  archivePrefix={arXiv},
  primaryClass={cs.IR},
  url={https://arxiv.org/abs/2608.24667}
}

@misc{sang2026searchatlas,
  title={SearchAtlas: Analyzing Agentic Search Strategies via Evidential Query Graphs},
  author={Jiacheng Sang and Mengyuan Li and Sanxing Chen and Yukun Huang and Yu Feng and Bhuwan Dhingra},
  year={2026},
  eprint={2609.10901},
  archivePrefix={arXiv},
  primaryClass={cs.CL},
  url={https://arxiv.org/abs/2609.10901}
}

@misc{mukhopadhyay2026bridgeevidence,
  title={Bridge Evidence: Static Retrieval Utility Does Not Predict Causal Utility in Multi-Step Agentic Search},
  author={Debayan Mukhopadhyay and Utshab Kumar Ghosh and Shubham Chatterjee},
  year={2026},
  eprint={2607.15253},
  archivePrefix={arXiv},
  primaryClass={cs.IR},
  url={https://arxiv.org/abs/2607.15253}
}

@misc{yang2018hotpotqa,
  title={HotpotQA: A Dataset for Diverse, Explainable Multi-hop Question Answering},
  author={Zhilin Yang and Peng Qi and Saizheng Zhang and Yoshua Bengio and William W. Cohen and Ruslan Salakhutdinov and Christopher D. Manning},
  year={2018},
  eprint={1809.09600},
  archivePrefix={arXiv},
  primaryClass={cs.CL},
  url={https://arxiv.org/abs/1809.09600}
}

@misc{trivedi2022musique,
  title={MuSiQue: Multihop Questions via Single-hop Question Composition},
  author={Harsh Trivedi and Niranjan Balasubramanian and Tushar Khot and Ashish Sabharwal},
  year={2022},
  eprint={2108.00573},
  archivePrefix={arXiv},
  primaryClass={cs.CL},
  url={https://arxiv.org/abs/2108.00573}
}

@misc{xie2026quest,
  title={{QUEST}: Training Frontier Deep Research Agents with Fully Synthetic Tasks},
  author={Jian Xie and Tianhe Lin and Zilu Wang and Yuting Ning and Yuekun Yao and Tianci Xue and Zhehao Zhang and Zhongyang Li and Kai Zhang and Yufan Wu and Shijie Chen and Boyu Gou and Mingzhe Han and Yifei Wang and Vint Lee and Xinpeng Wei and Xiangjun Wang and Yu Su and Huan Sun},
  year={2026},
  eprint={2605.24218},
  archivePrefix={arXiv},
  primaryClass={cs.CL},
  url={https://arxiv.org/abs/2605.24218}
}

@misc{li2026openresearcher,
  title={{OpenResearcher}: A Fully Open Pipeline for Long-Horizon Deep Research Trajectory Synthesis},
  author={Zhuofeng Li and Dongfu Jiang and Xueguang Ma and Haoxiang Zhang and Ping Nie and Yuyu Zhang and Kai Zou and Jianwen Xie and Yu Zhang and Wenhu Chen},
  year={2026},
  eprint={2603.20278},
  archivePrefix={arXiv},
  primaryClass={cs.IR},
  url={https://arxiv.org/abs/2603.20278v1}
}

@misc{miromind2026mirothinker,
  title={{MiroThinker-1.7 \& H1}: Towards Heavy-Duty Research Agents via Verification},
  author={{MiroMind Team} and others},
  year={2026},
  eprint={2603.15726},
  archivePrefix={arXiv},
  primaryClass={cs.CL},
  url={https://arxiv.org/abs/2603.15726v1}
}

@misc{tongyi2025deepresearch,
  title={Tongyi DeepResearch Technical Report},
  author={{Tongyi DeepResearch Team} and others},
  year={2026},
  eprint={2510.24701},
  archivePrefix={arXiv},
  primaryClass={cs.CL},
  url={https://arxiv.org/abs/2510.24701}
}

@misc{qiao2025webresearcher,
  title={WebResearcher: Unleashing Unbounded Reasoning Capability in Long-Horizon Agents},
  author={Zile Qiao and Guoxin Chen and Xuanzhong Chen and Donglei Yu and Wenbiao Yin and Xinyu Wang and Zhen Zhang and Baixuan Li and Huifeng Yin and Kuan Li and Rui Min and Minpeng Liao and Yong Jiang and Pengjun Xie and Fei Huang and Jingren Zhou},
  year={2025},
  eprint={2509.13309},
  archivePrefix={arXiv},
  primaryClass={cs.CL},
  url={https://arxiv.org/abs/2509.13309}
}

@misc{zhu2026lightthinker,
  title={{LightThinker++}: From Reasoning Compression to Memory Management},
  author={Yuqi Zhu and Jintian Zhang and Zhenjie Wan and Yujie Luo and Shuofei Qiao and Zhengke Gui and Da Zheng and Lei Liang and Huajun Chen and Ningyu Zhang},
  year={2026},
  eprint={2604.03679},
  archivePrefix={arXiv},
  primaryClass={cs.CL},
  url={https://arxiv.org/abs/2604.03679}
}

@misc{phan2026hle,
  title={Humanity's Last Exam},
  author={Long Phan and others},
  year={2026},
  eprint={2501.14249},
  archivePrefix={arXiv},
  primaryClass={cs.LG},
  doi={https://doi.org/10.1038/s41586-025-09962-4},
  url={https://arxiv.org/abs/2501.14249}
}

@misc{chen2025xbench,
  title={{xbench}: Tracking Agents Productivity Scaling with Profession-Aligned Real-World Evaluations},
  author={Kaiyuan Chen and Yixin Ren and Yang Liu and Xiaobo Hu and Haotong Tian and Tianbao Xie and Fangfu Liu and Haoye Zhang and Hongzhang Liu and Yuan Gong and Chen Sun and Han Hou and Hui Yang and James Pan and Jianan Lou and Jiayi Mao and Jizheng Liu and Jinpeng Li and Kangyi Liu and Kenkun Liu and Rui Wang and Run Li and Tong Niu and Wenlong Zhang and Wenqi Yan and Xuanzheng Wang and Yuchen Zhang and Yi-Hsin Hung and Yuan Jiang and Zexuan Liu and Zihan Yin and Zijian Ma and Zhiwen Mo},
  year={2025},
  eprint={2506.13651},
  archivePrefix={arXiv},
  primaryClass={cs.LG},
  url={https://arxiv.org/abs/2506.13651}
}

@misc{pham2025sealqa,
  title={{SealQA}: Raising the Bar for Reasoning in Search-Augmented Language Models},
  author={Thinh Pham and Nguyen Nguyen and Pratibha Zunjare and Weiyuan Chen and Yu-Min Tseng and Tu Vu},
  year={2026},
  eprint={2506.01062},
  archivePrefix={arXiv},
  primaryClass={cs.CL},
  url={https://arxiv.org/abs/2506.01062}
}

@misc{yao2022react,
  title={{ReAct}: Synergizing Reasoning and Acting in Language Models},
  author={Shunyu Yao and Jeffrey Zhao and Dian Yu and Nan Du and Izhak Shafran and Karthik Narasimhan and Yuan Cao},
  year={2023},
  eprint={2210.03629},
  archivePrefix={arXiv},
  primaryClass={cs.CL},
  url={https://arxiv.org/abs/2210.03629}
}

@misc{ho2020twowikimultihopqa,
  title={Constructing a Multi-Hop {QA} Dataset for Comprehensive Evaluation of Reasoning Steps},
  author={Xanh Ho and Anh-Khoa Duong Nguyen and Saku Sugawara and Akiko Aizawa},
  year={2020},
  eprint={2011.01060},
  archivePrefix={arXiv},
  primaryClass={cs.CL},
  url={https://arxiv.org/abs/2011.01060}
}

@misc{talmor2018complexwebquestions,
  title={The Web as a Knowledge Base for Answering Complex Questions},
  author={Alon Talmor and Jonathan Berant},
  year={2018},
  eprint={1803.06643},
  archivePrefix={arXiv},
  primaryClass={cs.CL},
  url={https://arxiv.org/abs/1803.06643}
}
\bibliographystyle{iclr2027_conference}

\appendix
\section{MPF Scoring and RCD Properties}
\label{app:method-details}

\subsection{Feature construction}

For a grounded fact $e$, let $p_e$ be its normalized predicate,
$\kappa_e$ its fact-type label, and $(v_i,\rho_i,\tau_i)$ its participants.
The selector uses
\begin{align}
\sigma(e)&=\left(p_e,\kappa_e,
  \operatorname{sort}[(\rho_i,\tau_i)]_{i=1}^{a}\right),\\
\Gamma(e)&=\{(p_e,\rho_i,\tau_i,v_i)\}_{i=1}^{a}.
\label{eq:scoring-features}
\end{align}
For branch $o$, $Z_{\mathrm{sch},t}^o$ contains its $\sigma(e)$ values and
$Z_{\mathrm{con},t}^o$ contains the union of its $\Gamma(e)$ values.
$Z_{\mathrm{doc},t}^o$ contains non-root documents retrieved, expanded, or
cited as evidence. $Z_{\mathrm{fact},t}^o$ contains stable identifiers for new
facts and for the source facts used to issue the branch's acquisition actions. All
four sets are reconstructed from the recorded branch trace; selection makes no
additional model call.

Exact ties in Equation~\ref{eq:retention-objective} follow the fixed subset
order induced by assigning BFS, DFS, and SA-RW to bit positions 0, 1, and 2.

\subsection{Why MPF favors balanced, nonredundant evidence}

Coverage alone favors larger subsets even when their branches repeatedly
acquire the same evidence. Within each channel, $r_{k,t}$ combines retained
coverage with branch efficiency, so repeated features reduce channel quality.
After max--min balance and mean quality have been matched, $n_t$ aggregates
efficiency across the four channels as a later tie-breaker. This hierarchy
rewards complementary evidence while preserving balance between semantic
structure and evidence acquisition.

\begin{proposition}[MPF selection behavior]
\label{prop:selector-behavior}
For any policy subset $A$,
\begin{equation}
\min\{s_t(A),v_t(A)\}
=\min_{\lambda\in[0,1]}
\left[\lambda s_t(A)+(1-\lambda)v_t(A)\right].
\label{eq:robust-balance}
\end{equation}
For a feature channel with a universe of $N>0$ items, suppose $A$ covers $u$
unique items across $\ell>0$ total branch items. Adding a branch containing $b$
items, of which $q$ are new, changes its channel score by
\begin{equation}
\Delta r
=\frac12\left[
\frac{q}{N}
+\frac{\ell q-u b}{\ell(\ell+b)}
\right].
\label{eq:marginal-retention}
\end{equation}
If $q=0$ and $u,b>0$, then $\Delta r<0$. Consequently, a branch that adds no
new feature in any channel and does not increase realized depth cannot outrank
the subset without that branch under Equation~\ref{eq:retention-objective}.
\end{proposition}

\begin{proof}
The expression in Equation~\ref{eq:robust-balance} is affine in $\lambda$, so
its minimum on $[0,1]$ is attained at an endpoint. For the second result, the
old channel score is $\tfrac12(u/N+u/\ell)$ and the new score is
$\tfrac12((u+q)/N+(u+q)/(\ell+b))$; subtraction gives
Equation~\ref{eq:marginal-retention}. When $q=0$, the change is
$-ub/[2\ell(\ell+b)]$. If this holds in every channel and depth does not
increase, the semantic, evidence, and nonredundancy coordinates cannot
improve, while the cardinality tie-breaker strictly favors the smaller subset.
\end{proof}

\subsection{RCD and the committed-state invariant}

For each policy $o$, let $\Frontier_t^o$ be the frontier it produces after
removing entities already expanded in the updated observed state, and let
$x_t^o$ be its first entity, or $\bot$ if the frontier is empty. Let
$N_t^o\subseteq\Frontier_t^o$ contain frontier entities absent from the current
committed entity hypergraph, let $\ell_t^o$ be realized depth, and let
$\beta_t^o$ be the bottleneck score of singleton policy subset $\{o\}$. \method selects
\begin{align}
o_t^*=\lexmax_{o\in\Ops}\bigg(&
\ind[x_t^o\ne\bot],
\ind[x_t^o\ne\bot\wedge x_t^o\notin V_{\Entity,t}^{\Com}],
\frac{|N_t^o|}{|\Frontier_t^o|},\notag\\
&\frac{|\Frontier_t^o|}{\max_{j\in\Ops}|\Frontier_t^j|},
\min\{\ell_t^o/H,1\},
\beta_t^o,
-\operatorname{rank}(o)\bigg),
\label{eq:continuation-objective}
\end{align}
where undefined ratios are zero and $\operatorname{rank}(o)$ is the fixed
policy order. If another round is scheduled, \method sets
$x_{t+1}=x_t^{o_t^*}$.

The RCD block in Figure~\ref{fig:method-overview} summarizes the separation
between retention and continuation.

For a selected continuation entity $x$, let $\operatorname{Supp}_{\Obs}(x)$ contain all of
its recorded support: the acquisition actions leading to it, their source facts and retrieved
documents, and all grounded facts extracted from those documents. The records
added to the committed state before the next round are
\begin{equation}
\mathcal K_{t+1}
=\operatorname{Supp}_{\Obs}(x_{t+1})
 \setminus\mathcal G_t^{\Com}.
\label{eq:support-closure}
\end{equation}

\begin{proposition}[Committed-state invariant]
\label{prop:committed-invariant}
After every completed round, the committed entity and document-navigation
hypergraphs are subgraphs of their observed counterparts. Every committed fact
retains its source document, and every committed document required by a
retained fact or selected continuation entity is reachable from $d_0$ through committed
document-navigation hyperedges. Adding $\mathcal K_{t+1}$ requires no new retrieval.
\end{proposition}

\begin{proof}
At initialization, both states contain the same root document and facts grounded
in it. During a round, Equation~\ref{eq:observed-update} adds every grounded
branch increment to the observed state. Equation~\ref{eq:committed-update}
copies selected increments and previously observed support records into the
committed state, so the subset relation is preserved. Each selected fact is
copied with its source-document identifier, and each copied acquisition action
connects an already reachable source document to its retrieved documents. If
continuation comes from an uncommitted branch,
Equation~\ref{eq:support-closure} copies all of its recorded support before
that continuation entity is used. All added records therefore already exist in
the observed state, establishing rooted reachability without additional
retrieval.
\end{proof}

\subsection{Expansion-step bound}

With three policies, \method scores $2^3-1=7$ nonempty policy subsets per round. The
full configuration executes at most three expansion steps per policy for
three rounds, giving 27 policy expansion steps. Cached results can reduce the
number of retrieval requests but do not change this bound.

\begin{figure}[H]
\centering
\fbox{\begin{minipage}{0.94\linewidth}
\textbf{Algorithm 1: Multi-round evidence-acquisition topology construction}

\smallskip
\textbf{Input:} resolved root $r=(d_0,v_0)$, representation $\varrho$, search policies $\Ops$,
admissible policy subsets $\mathfrak A$, budget schedule $\mathbf b$, continuation
rule $\mathsf{Cont}$.

\textbf{Initialize:} extract facts grounded in $d_0$; initialize the observed and
committed states from $d_0$, $v_0$, and these facts; set $\mathcal K_1=\emptyset$.

\textbf{For} $t=1,\ldots,T$:
(1) fork every $o\in\Ops$ from the same observed state and active entity;
(2) execute the policy expansion budget $H_{t,o}$;
(3) union all branch increments into the observed state;
(4) score every $A\in\mathfrak A$ and commit $\mathcal K_t$ plus the
increments in $A_t^*$;
(5) apply $\mathsf{Cont}$ to choose a continuation entity from the policy frontiers using
Equation~\ref{eq:continuation-objective};
(6) if another round will execute, add its required recorded support as
$\mathcal K_{t+1}$; stop if no continuation entity remains.

\textbf{Output:} committed state, writer input, observed state, branch traces,
and acquisition provenance.
\end{minipage}}
\caption{The parameterized \method constructor. LHR records branch increments, MPF
scores the admissible policy subsets and fuses the selected increments, and RCD separates evidence retention
from continuation. The experimental configuration uses three policies, all
seven nonempty subsets, and $H=T=3$; every branch executes retrieval
against the corpus.}
\label{fig:algorithm}
\end{figure}

\section{Pipeline and Measurement Specifications}
\label{app:pipeline-specifications}

\subsection{Generation roles and shared construction settings}
\label{app:generation-contract}

Table~\ref{tab:generation-roles} separates models that construct questions
from models that test or solve them. The same 640 root pairs $r=(d_0,v_0)$ are assigned to
every arm. Each arm uses the same KILT snapshot, $H=3$, $T=3$, and at most 27
policy expansion steps.

The ordinary-graph SA-RW arm exposes grounded binary projections of the same branch
trace whose parent $n$-ary facts are preserved by the hypergraph SA-RW
arm. The all-branch union arm commits all three branch increments.
The entity-only selector removes the document channel from the evidence score,
while the full \method selector uses the objective in
Equation~\ref{eq:retention-objective}.
The size-matched random control retains a deterministically seeded subset whose cardinality
matches the full \method selector's choice.

For downstream evaluation, every arm contributes 2,000 complete,
judged-correct teacher trajectories to the same SFT protocol and is evaluated on the
same BC-130 split.

\begin{table*}[ht]
\centering
\caption{Model roles in the six-arm construction ablation. Thinking is
disabled for all construction and no-tool calls. The trajectory teacher uses
its native reasoning mode and receives only the question and tools.}
\label{tab:generation-roles}
\small
\begin{tabular}{p{0.23\textwidth}p{0.18\textwidth}p{0.50\textwidth}}
\toprule
Role & Model & Inputs and information access \\
\midrule
Long-tail entity proposals & GPT-5.5 & Domain and proposal prompt; frozen before the construction ablation \\
Grounded-fact extraction & Kimi-K3 & Retrieved KILT documents; no downstream outcomes \\
Writer and editors & Kimi-K3 & Committed entity hypergraph,
  candidate answer, and its construction path; no uncommitted branches or selector
  scores \\
No-tool solver & GLM-5.1 & Question only; no tools, graph, evidence, or reference answer \\
No-tool answer judge & GPT-5.5 & Question, solver prediction, and reference answer \\
Trajectory teacher & Kimi-K3 & Question and the online search, open, find, and Python tools only \\
Trajectory answer judge & GPT-5.5 & Question, extracted prediction, and reference answer \\
\bottomrule
\end{tabular}
\end{table*}

\begin{table*}[ht]
\centering
\caption{Training recipes for the reported end-to-end checkpoints. The
11,651-trajectory training set is shared across backbones; Qwen3-30B-A3B also uses
a multi-teacher 16,792-trajectory recipe, marked with $\star$.}
\label{tab:system-recipe}
\scriptsize
\setlength{\tabcolsep}{3pt}
\begin{tabular}{L{0.14\textwidth}L{0.245\textwidth}L{0.245\textwidth}L{0.245\textwidth}}
\toprule
Component & Qwen3-30B-A3B (11,651 / 16,792$^{\star}$) & Qwen3.8-27B & Qwen3.5-35B-A3B \\
\midrule
Student & Qwen3-30B-A3B-Thinking-2507 & Qwen3.8-27B & Qwen3.5-35B-A3B \\
Teacher trajectories & 11,651 Kimi-K3 / 8,077 Kimi-K3 + 8,715 GLM-5.1
  & 11,651 Kimi-K3 & 11,651 Kimi-K3 \\
Unique QA & 11,651 / 13,171 & 11,651 & 11,651 \\
Optimization & SFT; 6 epochs; cosine LR; peak $5\times10^{-5}$; global batch 128
  & SFT; 6 epochs; cosine-to-min LR; peak $5\times10^{-6}$; minimum
    $5\times10^{-7}$; global batch 32
  & SFT; 6 epochs; cosine LR; peak $1\times10^{-5}$; global batch 32 \\
Sequence handling & 262,144 tokens; packing
  & 262,144 tokens; packing; Qwen3.8 native template; Hermes agent rendering
  & 262,144 tokens; packing; Qwen3.5 native template; Hermes agent rendering \\
Training endpoint & epoch 6 / epoch 6 & epoch 6 & epoch 6 \\
Evaluation judge & GPT-5.5 strict answer equivalence
  & GPT-5.5 strict answer equivalence
  & GPT-5.5 strict answer equivalence \\
\bottomrule
\end{tabular}
\end{table*}

\FloatBarrier

\subsection{Training-data curation}
\label{app:curation}

The 11,651-trajectory \method training set is selected by a fixed curation
policy. It requires
a judged-correct teacher trajectory, an extractable nonempty final prediction, an
acceptable terminal status, no benchmark-URL leakage, no recognized tool-error
response, and a unique normalized question. It then applies the fixed caps in
Table~\ref{tab:curation-caps}. Filtering selects complete trajectories without editing
their messages.

\begin{table}[H]
\centering
\caption{Implemented behavior and size caps for the 11,651-trajectory training set.}
\label{tab:curation-caps}
\scriptsize
\begin{tabular}{lr@{\qquad}lr}
\toprule
Quantity & Maximum & Quantity & Maximum \\
\midrule
Assistant turns & 100 & Total tool calls & 220 \\
Search / Open calls & 120 / 90 & Find / Python calls & 50 / 8 \\
Search per assistant turn & 1.6 & Tools per assistant turn & 3.6 \\
Total message characters & 420K & Tool-response characters & 360K \\
Single tool response & 80K & Reasoning characters & 80K \\
\bottomrule
\end{tabular}
\end{table}

\subsection{Multi-teacher supervision for Qwen3}
\label{app:qwen3-teacher-mixture}

The starred Qwen3 recipe combines 8,077 curated Kimi-K3 trajectories with
8,715 curated GLM-5.1 trajectories, yielding 16,792 trajectories over 13,171
unique questions. The pools overlap on 3,621 questions, for which the recipe
retains independently generated trajectories from both teachers. This design
increases task coverage while exposing the student to complementary search
behaviors on shared tasks.

\begin{figure}[H]
  \centering
  \includegraphics[width=\textwidth]{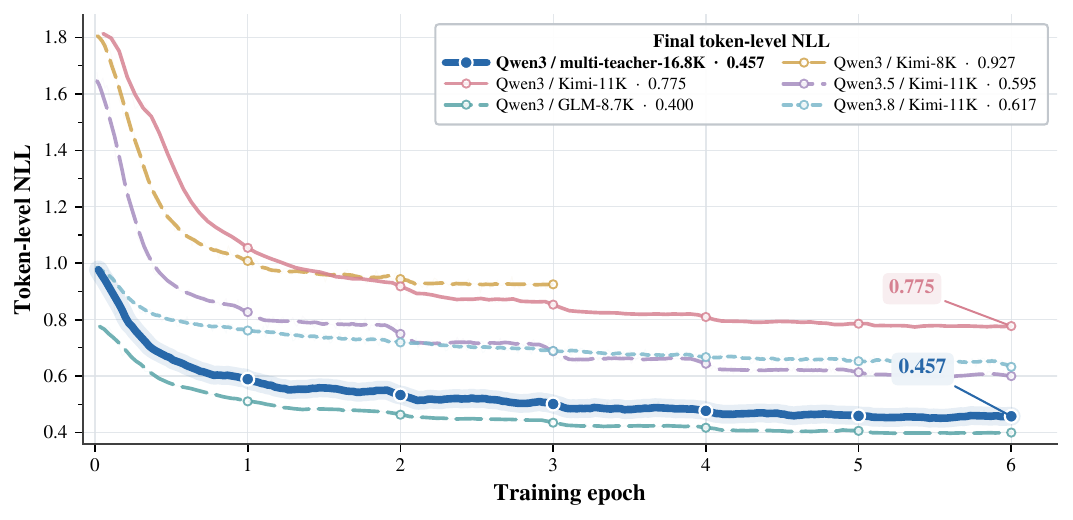}
  \caption{Token-level NLL under single- and multi-teacher SFT. Faint lines show
  step-level losses, emphasized curves show smoothed trends, and markers denote
  completed epochs. Under the same Qwen3 training protocol, GLM-5.1-only and
  multi-teacher SFT converge below
  Kimi-11K SFT; the dashed Kimi-8K curve provides a source-matched Kimi-only
  reference under the original three-epoch recipe. The Kimi-11K curves compare
  student backbones trained on the same 11,651 trajectories.}
  \label{fig:teacher-mixture-loss}
\end{figure}

We use multi-teacher supervision after observing a substantial difference in
how readily Qwen3-30B fits trajectories from the two teachers.
Figure~\ref{fig:teacher-mixture-loss} compares token-level negative
log-likelihood (NLL) across single- and multi-teacher SFT. The matched-protocol
Kimi-11K, GLM-5.1-only, and multi-teacher runs use the same backbone, six-epoch
protocol, cosine schedule with peak learning rate $5\times10^{-5}$, global
batch 128, 262,144-token context, and sequence packing. The figure also shows
the source-matched 8,077-trajectory Kimi run under its original three-epoch
recipe. The mean/final NLL is 0.935/0.775 for Kimi-11K SFT, 0.460/0.400 for
GLM-5.1-only SFT, and 0.529/0.457 for multi-teacher SFT. Relative to Kimi-11K
SFT, multi-teacher SFT also raises full BrowseComp accuracy from 43.76\% to
50.47\% under anti-contamination evaluation. The matched-protocol single-teacher contrast is consistent with a teacher--student
capacity gap, while the mixed result suggests that the more readily learned
GLM-5.1 trajectories provide complementary supervision that helps Qwen3
benefit from a training set retaining Kimi-K3 trajectories. The remaining
curves place this pattern in cross-backbone context: under their respective training
recipes, Kimi-only final NLL is 0.775 for Qwen3, 0.595 for Qwen3.5, and 0.617
for Qwen3.8.

\subsection{MPF behavior and sensitivity}
\label{app:selector-sensitivity}

For channel $k$ in round $t$, we measure overlap across the full three-policy
candidate pool as
\begin{equation}
\operatorname{Overlap}_{k,t}
=1-\frac{\left|\bigcup_{o\in\Ops}Z_{k,t}^{o}\right|}
        {\sum_{o\in\Ops}|Z_{k,t}^{o}|}.
\label{eq:branch-overlap}
\end{equation}
This is the complement of the efficiency term used by the selector when
$A=\Ops$. We average the four relation-pattern, entity-role, document, and fact channels;
every channel is nonempty in the analyzed decisions.
Table~\ref{tab:selector-overlap} shows that the increase occurs in every
channel.

\begin{table}[H]
\centering
\caption{Cross-branch overlap and singleton retention by construction round
(\%).}
\label{tab:selector-overlap}
\small
\begin{tabular}{lrrr}
\toprule
Statistic & Round 1 & Round 2 & Round 3 \\
\midrule
Relation-pattern overlap & 41.41 & 58.21 & 57.87 \\
Entity-role overlap & 41.85 & 58.50 & 58.00 \\
Document overlap & 35.70 & 55.05 & 54.23 \\
Fact overlap & 41.04 & 58.18 & 57.66 \\
Mean cross-branch overlap & 40.00 & 57.49 & 56.94 \\
Singleton retention & 28.98 & 80.45 & 80.62 \\
\bottomrule
\end{tabular}
\end{table}

For constructions that reach both rounds, mean cross-branch overlap increases by 17.92
points from round 1 to 2 and by 4.18 points from round 2 to 3. Thus the small
change between the unpaired round-2 and round-3 aggregates reflects cohort
composition rather than a reversal of the within-construction trend.

Table~\ref{tab:selector-distribution} weights each construction decision by the
number of curated training trajectories derived from that construction, matching its frequency
in the SFT data. Counting each of the 3,566 constructions with complete selector
records once produces 9,291 selection rounds and the distribution in
Table~\ref{tab:selector-sensitivity}. The ordering of all seven subsets is
unchanged, and no share moves by more than 0.74 percentage points. The
unique-construction cross-branch overlap means are 40.37\%, 57.14\%, and 56.54\% in rounds 1--3;
the paired increases are 17.59 and 3.97 points. RCD selects a continuation policy outside
the retained policy subset in 2,096/5,725 transitions (36.61\%), compared with
36.75\% under training-trajectory weighting.

\begin{table}[H]
\centering
\caption{Selector distribution under training-trajectory and unique-construction weighting
(\%). The analysis uses trajectories with complete scores for all seven
candidate policy subsets.}
\label{tab:selector-sensitivity}
\small
\begin{tabular}{lrr}
\toprule
Retained policy subset & Training-trajectory weighted & Unique-construction weighted \\
\midrule
BFS & 36.29 & 35.55 \\
DFS+SA-RW & 18.65 & 19.17 \\
DFS & 14.40 & 14.83 \\
BFS+SA-RW & 10.88 & 10.78 \\
SA-RW & 10.14 & 10.13 \\
BFS+DFS+SA-RW & 5.39 & 5.47 \\
BFS+DFS & 4.25 & 4.07 \\
\bottomrule
\end{tabular}
\end{table}

\subsection{Construction-path alignment}
\label{app:topology-fidelity}

For trajectory $i$, let $P_i^{-}$ be its ordered construction path after
removing the answer node, $B_i^{-}$ its non-answer bridge terms, and $D_i^{-}$
its non-answer source documents. A path node is represented in the final question
when the question contains its normalized entity name, its recorded
obfuscation, or a grounded clue sharing at least three informative terms with
the node evidence and attaining token-cosine similarity of at least 0.30. The
question-side path coverage is the macro-average
\begin{equation}
F_Q=\frac{1}{N}\sum_{i=1}^{N}\frac{1}{|P_i^{-}|}
    \sum_{v\in P_i^{-}}\mathbb{I}[v\text{ is represented in }q_i].
\end{equation}

In the trajectory teacher's rollout, a bridge is recovered when it appears in a
search query. A path node is recovered when the teacher searches its entity,
opens a page whose title names it, or opens one of its recorded source
documents. Source-document matching normalizes URL encoding, Wikipedia titles,
fragments, and query strings. We also report the fraction of trajectories that
open at least one document in $D_i^{-}$ and the longest-common-subsequence (LCS)
recall between $P_i^{-}$ and the nodes' first-observation order.

The two controls preserve the unchanged $(q_i,\text{trajectory}_i)$ pair while
replacing its associated construction through a circular half-shift or a seeded
random derangement. They preserve model behavior, question difficulty, and tool
budget while breaking construction-path alignment.

\begin{table}[H]
\centering
\caption{Alignment between construction paths, final questions, and teacher
search across all 11,651 curated trajectories. Metrics are percentages; Eligible
is a count. Each metric excludes the answer node and its source documents;
source opening is defined when at least one non-answer source URL is recorded.}
\label{tab:topology-fidelity}
\scriptsize
\setlength{\tabcolsep}{4.5pt}
\begin{tabular}{lrrrr}
\toprule
Signal & Aligned & Half-shift & Random & Eligible \\
\midrule
Path-node coverage in the question & 62.78 & 0.76 & 0.83 & 11,651 \\
$\geq 2$ path nodes represented & 82.52 & 0.80 & 0.91 & 11,651 \\
Construction bridge terms searched & 51.04 & 0.69 & 0.67 & 11,624 \\
Path nodes recovered by the teacher & 59.95 & 0.71 & 0.75 & 11,651 \\
$\geq 1$ construction source opened & 66.37 & 0.24 & 0.31 & 6,741 \\
Path-order LCS recall & 41.52 & 0.68 & 0.69 & 11,651 \\
\bottomrule
\end{tabular}
\end{table}

All 11,651 trajectories join exactly to their recorded synthesized QA, and every
teacher user message matches the final question. The online rollouts issue
174,670 Open calls, of which 165,808 succeed (94.93\%), and 11,610
trajectories open at least one online document. Varying the grounded-clue
threshold from 0.25 to 0.35 changes aligned path-node coverage from 67.09\%
to 57.88\%; the corresponding random-control values remain between 1.03\% and
0.67\%.

\subsection{\method--QUEST comparison details}
\label{app:quest-diagnostic}

We compare \method with QUEST \citep{xie2026quest} at a similar training-trajectory count.
Both recipes use Kimi-K3 rollouts, six-epoch SFT of Qwen3.8-27B, and the same
online evaluation on the QUEST BC-130 split and larger BC-200 diagnostic.

The comparison uses 4,670 \method trajectories and 4,516 QUEST trajectories.
On the BC-200 diagnostic, the full 11,651-trajectory \method checkpoint answers 152/200
questions (76.0\%); its headline result remains the complete BrowseComp
evaluation in Table~\ref{tab:benchmark-results}.

Both teacher rollouts use Kimi-K3 with temperature 1.0, nucleus probability
0.95, a 32,768-token per-response output cap, at most 500 model loops, and the
registered \texttt{browser.search/open/find} and \texttt{python} tools.
Table~\ref{tab:quest-contract} summarizes the shared rollout, training, and
evaluation configuration.

\begin{table*}[ht]
\centering
\caption{Training and evaluation settings for the matched \method--QUEST
data-recipe comparison.}
\label{tab:quest-contract}
\small
\begin{tabular}{p{0.20\textwidth}p{0.35\textwidth}p{0.35\textwidth}}
\toprule
Component & \method & QUEST \\
\midrule
Question population & 4,670 \method questions
  & 4,670 released objective questions \citep{xie2026quest} \\
Teacher and tools & Kimi-K3; search, open, find, Python
  & Kimi-K3; search, open, find, Python \\
Teacher rollout decoding & temperature 1.0; top-$p$ 0.95; 32,768-token output cap;
  500 loops
  & temperature 1.0; top-$p$ 0.95; 32,768-token output cap; 500 loops \\
Training trajectories / tool calls & 4,670 / 243,613 & 4,516 / 135,898 \\
Student training & Qwen3.8-27B; packed 262,144-token sequences;
  peak/min LR $5\times10^{-6}/5\times10^{-7}$; global batch 32
  & Same \\
Training epochs & 6 & 6 \\
Student evaluation & Qwen3.8-27B; 32,768-token output cap; QUEST BC-130 and
  BC-200 diagnostic; online four tools; GPT-5.5 judge
  & Same \\
QUEST BC-130 result & 89/130 (68.46\%) & 78/130 (60.00\%) \\
BC-200 diagnostic result & 130/200 (65.00\%) & 103/200 (51.50\%) \\
\bottomrule
\end{tabular}
\end{table*}

\FloatBarrier

\section{Detailed Measurement Protocol}
\label{app:measurement-protocol}

\subsection{Benchmark protocols}
\label{app:benchmark-protocol}

Our online evaluation covers all 1,266 BrowseComp questions, the 100-question
xBench-DeepSearch-2510 set, all 111 SEAL-0 questions, and all 2,158 HLE-Text
questions. Each uses search, page opening, in-page finding, and sandboxed
computation. The agent receives no construction-time hypergraphs, reference answer, or
supporting documents. The profile permits at most 500 tool calls within 501
model rounds.

Because public benchmark artifacts can be indexed by Web search, the
anti-contamination protocol used for all ReAct and \method results in
Table~\ref{tab:benchmark-results} blocks Hugging Face and other identified
benchmark-related sources at both the search and page-opening layers. The
remaining evaluation settings follow the protocol above.

Within each benchmark, GPT-5.5 receives the question, prediction, and frozen
reference answer under the corresponding frozen answer-equivalence prompt and
returns one judgment for every benchmark item. We report
\begin{equation}
\operatorname{Accuracy}=
\frac{N_{\mathrm{judged\ correct}}}{N_{\mathrm{benchmark\ questions}}},
\end{equation}
with every benchmark question in the denominator.

\subsection{Six-arm construction ablation measurements}
\label{app:ablation-measurements}

\subsubsection{Treewidth diagnostic}
\label{app:high-width}

For an entity hypergraph $G$, let $P(G)$ be its primal projection:
two entities are adjacent when they participate in the same entity
hyperedge. We report
\begin{equation}
\ind[\hat w(G)\geq4],
\end{equation}
where $\hat w(G)$ is the treewidth of $P(G)$ computed exactly for at most 12
vertices and otherwise estimated by the smaller width returned by min-degree
and min-fill elimination. We use this quantity as a relative treewidth
diagnostic across the six ablation arms.

\subsubsection{Outcome and tool-use metrics}

For each arm, the tool-required rate is
\begin{equation}
\operatorname{ToolRequired}=
\frac{N_{\mathrm{valid\ no\mbox{-}tool\ decisions}}-
      N_{\mathrm{solved\ without\ tools}}}
     {N_{\mathrm{valid\ no\mbox{-}tool\ decisions}}}.
\end{equation}
For the six-arm construction ablation, teacher solve rate is computed
separately from benchmark accuracy:
\begin{equation}
\operatorname{TeacherSolve}_{a}=
\frac{N_{\mathrm{judged\ correct},a}}
     {N_{\mathrm{complete\ teacher\ trajectories},a}},
\end{equation}
where the denominator is the fixed 1,800-trajectory sample for arm $a$.
GPT-5.5 is the answer judge for this analysis; the trajectories themselves
were produced with the same Kimi-K3 rollout settings.

For a trajectory, Calls counts the structured tool calls issued across all
teacher messages. Sources counts the distinct source URLs recorded on nodes and
hyperedges in the committed entity hypergraph supplied to the writer. The main
ablation table reports both means over judged-correct teacher trajectories.

Every trajectory is linked to its root pair, acquisition actions, committed state,
writer record, filter decisions, no-tool request, teacher trajectory, final
prediction, answer judgment, and training membership. Counts are reported
separately for generated items, items without infrastructure failures, judged
items, and training examples. Comparisons
use frozen question denominators and the same training and evaluation protocol
across arms.

\begin{table*}[ht]
\centering
\caption{Tool-use diagnostics for the six ablation arms. Calls$_{\mathrm{all}}$
uses all 1,800 trajectories per arm; Calls$_{\mathrm{corr}}$ uses only
judged-correct teacher trajectories. Open/search is a call-count ratio. Open success is
the share of Open calls returning content; Find execution includes both valid
match and no-match responses, while Find match is the share of all Find calls
that return a match.}
\label{tab:mechanism-results}
\small
\resizebox{\textwidth}{!}{%
\begin{tabular}{lrrrrrr}
\toprule
Arm & Calls$_{\mathrm{all}}$ & Calls$_{\mathrm{corr}}$ & Open/search
    & Open success & Find execution & Find match \\
\midrule
Ordinary-graph SA-RW & 29.07 & 27.47 & 0.522 & 90.52 & 91.91 & 57.29 \\
Hypergraph SA-RW & 30.73 & 28.71 & 0.509 & 91.31 & 90.05 & 58.81 \\
All-branch union & 33.63 & 31.10 & 0.500 & 91.76 & 93.04 & 58.16 \\
Entity-only selector & 33.18 & 30.69 & 0.476 & 91.09 & 92.71 & 57.53 \\
\method (full) & 32.99 & 31.60 & 0.504 & 91.46 & 92.52 & 57.00 \\
Size-matched random & 32.30 & 30.04 & 0.496 & 91.30 & 93.19 & 56.90 \\
\bottomrule
\end{tabular}
}
\end{table*}

\FloatBarrier
\raggedbottom

\section{Complete Recorded Example: From a Long-Tail Entity to a Teacher Trajectory}
\label{app:qualitative-trace}

\definecolor{caseink}{RGB}{35,48,65}
\definecolor{casebluebg}{RGB}{239,246,252}
\definecolor{caseorangebg}{RGB}{253,246,237}
\definecolor{casegreenbg}{RGB}{238,248,242}
\definecolor{casegoldbg}{RGB}{251,247,232}
\definecolor{casegraybg}{RGB}{246,247,249}

\newcommand{\casebox}[3]{%
  \par\smallskip\noindent
  \setlength{\fboxsep}{6pt}%
  \fcolorbox{#1}{#2}{%
    \parbox{\dimexpr\linewidth-2\fboxsep-2\fboxrule\relax}{#3}}%
  \par\smallskip
}
\newcommand{\caseheading}[2]{%
  \par\medskip\noindent
  \textcolor{#1}{\bfseries #2}\par\vspace{1pt}
  \noindent\textcolor{#1}{\rule{\linewidth}{0.5pt}}\par\smallskip
}

This section traces one recorded \method example through the artifacts produced
at each stage. The root is \emph{Uprising of Ivaylo}; the generated answer is
\emph{Bulgarians}. We selected this generated example because its construction
record, question revisions, no-tool gate, complete 85-call teacher rollout, and
answer judgment can be joined by the same task key. The case illustrates the
pipeline artifact chain; dataset curation is reported separately in
Appendix~\ref{app:curation}.

\noindent\textbf{Artifact chain.}\quad
Long-tail proposal $\rightarrow$ KILT root resolution $\rightarrow$ root fact
extraction $\rightarrow$ three-round acquisition $\rightarrow$ committed state
$\rightarrow$ writer evidence packet $\rightarrow$ question edits $\rightarrow$
no-tool gate $\rightarrow$ independent teacher trajectory $\rightarrow$ answer
judgment.

\subsection{Root Proposal, Resolution, and Graph Initialization}

The long-tail proposer emits an entity record before any graph construction.
The recorded fields for this case are:

\casebox{acquireblue}{casebluebg}{
\textcolor{acquireblue}{\bfseries Long-tail proposal record}\par
\small
\begin{tabularx}{\linewidth}{@{}L{0.25\linewidth}X@{}}
\texttt{name} & \emph{Uprising of Ivaylo} \\
\texttt{domain} & peasant rebellion \\
\texttt{description} & A late thirteenth-century Bulgarian peasant and military
revolt led by Ivaylo against royal and Mongol pressures. \\
Disambiguation hint & \texttt{Ivaylo Bulgaria 1277 1280} \\
\end{tabularx}
}

The resolver queries KILT with \texttt{Uprising of Ivaylo}. The rank-1 result is
an exact normalized-title match to \texttt{kilt://Uprising of Ivaylo}. Its
retrieved opening span states that the uprising was a rebellion of the
Bulgarian peasantry against Emperor Constantine Tikh and the Bulgarian
nobility. A grounded extractor turns this single span into the following four
initial entity hyperedges:

\begin{center}
\begin{minipage}{0.98\linewidth}
\small
\textbf{Initial entity hypergraph records}\par\vspace{3pt}
\renewcommand{\arraystretch}{1.10}
\begin{tabularx}{\linewidth}{@{}L{0.25\linewidth}L{0.29\linewidth}X@{}}
\toprule
Predicate & Participants & Grounding \\
\midrule
\texttt{was a rebellion against}
& Uprising of Ivaylo; Constantine Tikh
& ``rebellion of the Bulgarian peasantry against the incompetent rule of
Emperor Constantine Tikh and the Bulgarian nobility'' \\
\texttt{was a rebellion against}
& Uprising of Ivaylo; Bulgarians
& same retrieved span; \texttt{Bulgarians} is bound as the target group \\
\texttt{was a rebellion of}
& Uprising of Ivaylo; Bulgarians
& same retrieved span; \texttt{Bulgarians} is bound as the rebel group \\
\texttt{was a rebellion against the incompetent rule of}
& Uprising of Ivaylo; Constantine Tikh
& same retrieved span; \texttt{Constantine Tikh} is bound as the ruler \\
\bottomrule
\end{tabularx}
\end{minipage}
\end{center}

These four initial edges are binary instances in an entity hypergraph that also
supports higher-order relations. They provide grounded frontier entities---most
importantly \emph{Bulgarians} and \emph{Constantine Tikh}---from which the three
policies can take their first distinct navigation actions. A higher-order edge
appears after the first acquisition round and later becomes the question's
answer anchor.

\subsection{Three-Round Acquisition and Selection}

Each round starts from the shared observed state. BFS, DFS, and self-avoiding
random walk (SA-RW) are each budgeted for up to three logical searches, and
every returned fact is attached to the query and KILT document that made it
reachable. MPF evaluates all seven nonempty policy subsets; RCD then selects the
next construction frontier independently of the retained subset.

\begin{center}
\begin{minipage}{0.98\linewidth}
\small
\textbf{Recorded construction trace}\par\vspace{3pt}
\renewcommand{\arraystretch}{1.12}
\begin{tabularx}{\linewidth}{@{}C{0.065\linewidth}L{0.14\linewidth}X L{0.14\linewidth}L{0.165\linewidth}@{}}
\toprule
Round & Active entity & Queries issued by the branches & Retained subset & Next frontier \\
\midrule
1 & \emph{Uprising of Ivaylo}
& BFS/DFS: \texttt{constantine tikh of bulgaria} $\rightarrow$
  \texttt{bulgarians} $\rightarrow$ \texttt{macedonians (ethnic group)};
  SA-RW: \texttt{bulgarians} $\rightarrow$ \texttt{y-dna}
& BFS, $0.889$
& BFS $\rightarrow$ \emph{Romanians} \\
2 & \emph{Romanians}
& BFS/DFS: \texttt{romanians} $\rightarrow$ \texttt{balkans} $\rightarrow$
  \texttt{transylvania}; SA-RW: \texttt{romanians} $\rightarrow$
  \texttt{transylvania} $\rightarrow$ \texttt{kingdom of romania}
& SA-RW, $0.942$
& \textbf{BFS} $\rightarrow$ \emph{Romanian Revolution} \\
3 & \emph{Romanian Revolution}
& BFS: \texttt{romanian revolution} $\rightarrow$
  \texttt{socialist republic of romania} $\rightarrow$ \texttt{nicolae
  ceausescu}; DFS ends at \texttt{communist state}; SA-RW ends at
  \texttt{communist}
& DFS, $0.853$
& DFS $\rightarrow$ \emph{Juche} (horizon reached) \\
\bottomrule
\end{tabularx}
\end{minipage}
\end{center}

Round 2 makes both selection mechanisms concrete. The seven recorded MPF
scores are shown below. The table reports $(s_t,v_t,n_t)$. From these values,
MPF forms the stored objective tuple
$(\min\{s_t,v_t\},(s_t+v_t)/2,n_t,-|A|)$ and appends a deterministic
subset-order key. MPF compares the full tuple lexicographically.

\begin{center}
\begin{minipage}{0.92\linewidth}
\footnotesize
\textbf{Round 2 candidate subsets}\par\vspace{3pt}
\renewcommand{\arraystretch}{1.08}
\begin{tabular}{@{}lccc@{\qquad}lccc@{}}
\toprule
Subset & $s_t$ & $v_t$ & $n_t$ & Subset & $s_t$ & $v_t$ & $n_t$ \\
\midrule
BFS & 0.736 & 0.846 & 1.000 & BFS+SA-RW & 0.883 & 0.817 & 0.642 \\
DFS & 0.736 & 0.846 & 1.000 & DFS+SA-RW & 0.883 & 0.817 & 0.642 \\
BFS+DFS & 0.569 & 0.596 & 0.500 & BFS+DFS+SA-RW & 0.827 & 0.720 & 0.461 \\
\textbf{SA-RW} & \textbf{1.000} & \textbf{0.942} & \textbf{1.000}
& & & & \\
\bottomrule
\end{tabular}
\end{minipage}
\end{center}

The serialized fields \texttt{reasoning\_value} and
\texttt{evidence\_value} correspond to $s_t$ and $v_t$. The corresponding
recorded decision is:

\casebox{verifygreen}{casegreenbg}{
\textcolor{verifygreen}{\bfseries Round 2: retained evidence and continuation}\par
\footnotesize\ttfamily
``retained\_subset'': \{``operators'': [``self\_avoiding\_random\_walk''],\par
\hspace*{1.4em}``reasoning\_value'': 1.000,
``evidence\_value'': 0.942,\par
\hspace*{1.4em}``objective'': [0.942, 0.971, 1.000, -1, -4]\}\par
``continuation'': \{``selected\_operator'': ``breadth\_first\_search'',\par
\hspace*{1.4em}``active\_tip\_entity\_name'': ``romanian revolution'',
``scheduled\_for\_next\_round'': true\}
}

Thus, SA-RW supplies the evidence committed after round 2, but round 3 begins
from the BFS frontier at \emph{Romanian Revolution}. This is the recorded RCD
event: retention answers which evidence should be exposed downstream, whereas
continuation answers where acquisition should proceed next.

Across all branches, the observed state contains 37 entities, 39 entity
hyperedges, 42 documents, and 26 document-navigation hyperedges. Selective
retention produces a committed state with 36 entities, 37 entity hyperedges, 28
documents, and 11 document-navigation hyperedges. The key higher-order record is:

\casebox{teachgold}{casegoldbg}{
\textcolor{teachgold}{\bfseries Committed answer-anchor hyperedge}\par
\small
\texttt{predicate: situates\_in\_cluster\_with}\par
\texttt{participants: [Bulgarians, Romanians, Macedonians, Gagauzes]}\par
\texttt{source: kilt://Bulgarians}\par
\textit{Evidence span:} ``the whole genome SNP data situates Bulgarians in a
cluster with Romanians, Macedonians and Gagauzes.''
}

The four-way relation supplies the answer anchor. Other committed edges make
each non-answer participant describable through independently retrievable
relations, rather than naming it directly in the question.

\subsection{Writer Input, Question Realization, and Screening}

The writer packet contains the complete committed entity view: 36 entity nodes
and 37 entity hyperedges represented as grounded facts from nine KILT source
documents. It includes neither policy identities nor MPF scores nor the
construction search log. Five records used visibly in the realized question
are listed below.

\caseheading{caseink}{Selected records from the writer evidence packet}
{\small\raggedright
\textbf{Bulgarians.} \texttt{situates\_in\_cluster\_with} $\rightarrow$
Romanians, Macedonians, and Gagauzes. The evidence span places the four groups
in one whole-genome SNP cluster.\par\smallskip
\textbf{Macedonians (ethnic group).}
\texttt{share\_lineages\_with} $\rightarrow$ Greeks and Romanians.\par\smallskip
\textbf{Kingdom of Romania.} \texttt{was} $\rightarrow$ constitutional
monarchy; \texttt{existed\_until} $\rightarrow$ Michael I's 1947 abdication;
\texttt{proclaimed\_as} $\rightarrow$ socialist republic.\par\smallskip
\textbf{Socialist Republic of Romania.} \texttt{was\_under} $\rightarrow$
Marxist-Leninist one-party rule from 1947 to 1989.\par\smallskip
\textbf{Romanians; Communist state.} \texttt{could\_be\_found\_in}
$\rightarrow$ Balkans; \texttt{adopted} $\rightarrow$ Juche.
}

The initial writer output contains direct concepts such as
\emph{constitutional monarchy}, \emph{Balkan}, and \emph{Juche}. The recorded
graph-grounded editing stage replaces them as follows:

\begin{center}
\begin{minipage}{0.98\linewidth}
\small
\textbf{Recorded question edits}\par\vspace{3pt}
\renewcommand{\arraystretch}{1.10}
\begin{tabularx}{\linewidth}{@{}L{0.20\linewidth}X@{}}
\toprule
Direct concept & Relational clue in the final question \\
\midrule
\emph{constitutional monarchy}
& ``the governance system that was ended by the abdication of King Michael I
of Romania'' \\
\emph{Balkan}
& ``the region where many Vlachs could be found'' \\
\emph{Juche}
& ``the ideology that was adopted by the state established in North Korea'' \\
\bottomrule
\end{tabularx}
\end{minipage}
\end{center}

\casebox{writeorange}{caseorangebg}{
\textcolor{writeorange}{\bfseries Final generated question}\par
\small\itshape
What ethnic group is situated in a genetic cluster alongside the inhabitants
of the Eastern European country that was historically under the governance
system that was ended by the abdication of King Michael I of Romania, a South
Slavic people native to the region where many Vlachs could be found, and a
Turkic group, where the country in question became a socialist republic under
a Marxist-Leninist one-party system, and the South Slavic people share lineages
with a Hellenic population native to a Mediterranean nation, which in turn is
where a particular governance system that later adopted the ideology that was
adopted by the state established in North Korea was established?
}

The stage-1, enhanced-question, and post-edit validators all return
\texttt{ok: true}; the diversity selector retains the task. In the no-tool gate,
the solver answers \emph{Romanians}. The judge compares this prediction with
\emph{Bulgarians}, marks it incorrect, and therefore passes the question to
teacher rollout.

\casebox{caseink}{casegraybg}{
\small
\textbf{No-tool gate record.}\quad
\texttt{model\_no\_tool\_answer:} ``The ethnic group is the
\textbf{Romanians}.''\quad
\texttt{judge\_response: incorrect}\quad
\texttt{gate\_status: not\_solved}
}

\subsection{Native Excerpts from the Teacher Trajectory}

The independent teacher receives the final question and the standard tool
interface, not the construction-time hypergraphs. Its recorded trajectory contains 130
messages and 85 browser calls: 40 searches, 25 page opens, and 20 within-page
finds. The excerpts below reproduce the original messages, tool arguments, and
returned lines; ellipses mark omitted spans, citation markers are rendered as
cursor--line ranges, and line wrapping is normalized.

\caseheading{acquireblue}{Native excerpt A: decompose the question and form a hypothesis}
{\footnotesize\raggedright
\textbf{Assistant reasoning (message 2).}
``We need solve convoluted question. Need identify ethnic group. Need browse
sources and cite. Let's parse. [\ldots] Eastern European country [\ldots]
Kingdom of Romania abolished Dec 30 1947, Romanian People's Republic.
Inhabitants Romanians. [\ldots] Asked ethnic group.''\par\smallskip
\textbf{Tool call.}\quad
\texttt{browser.search(\{``query'': ``genetic cluster Romanians Bulgarians}
\texttt{Gagauz ethnic group cluster''\})}\par\smallskip
\textbf{Tool response (message 3).}
\texttt{L11--L13: Genetic studies on Bulgarians [\ldots] the southeastern group}
\texttt{(Bulgarians and Macedonians) in a cluster with Romanians [\ldots]}\par
\texttt{L14--L16: The Genetic Variability of Present-Day Bulgarians [\ldots]}
\texttt{Bulgarian samples form a cluster alongside Romanians, North Macedonians}
\texttt{[\ldots]}\par\smallskip
\textbf{Updated reasoning (message 4).}
``Search result likely genetic studies on Bulgarians says [\ldots] Asked
`What ethnic group is situated in a genetic cluster alongside Romanians,
Macedonians, and Gagauzes' [\ldots] likely Bulgarians.''
}

The search result is treated as a hypothesis rather than an answer. The
teacher next verifies the non-answer entities encoded by the question. The
following messages are reproduced from the middle of the same trajectory.

\caseheading{caseink}{Native excerpt B: resolve the non-answer clue entities}
{\footnotesize\raggedright
\textbf{Assistant reasoning and parallel tool calls (message 25).}
``Find `South Slavic', `lineages'.''\par
\texttt{browser.find(\{``cursor'': 11, ``pattern'': ``South Slavic ethnic group''\})}\par
\texttt{browser.find(\{``cursor'': 11, ``pattern'': ``lineages are also''\})}\par
\texttt{browser.find(\{``cursor'': 11, ``pattern'': ``Vlachs''\})}\par\smallskip
\textbf{Tool responses (messages 29, 32, and 37, excerpts).}\par
\texttt{[18] L424--L425: Vlachs (Aromanians) [\ldots] also inhabited this area}
\texttt{in the Middle Ages [\ldots]}\par
\texttt{[17] L1934--L1941: Such lineages are also typically found in [\ldots]}
\texttt{Greeks, Albanians, Romanians and Gagauzes.}\par
\texttt{[20] L220--L224: [a] South Slavic ethnic group native to the region of}
\texttt{Macedonia in Southeast Europe.}\par\smallskip
\textbf{Parallel searches (message 58, selected calls).}\par
\texttt{browser.search(\{``query'': ``King Michael abdication December 1947}
\texttt{Romanian monarchy ended People's Republic source Britannica''\})}\par
\texttt{browser.search(\{``query'': ``Gagauz Turkic ethnic group Britannica''\})}\par\smallskip
\textbf{Tool response (message 62, excerpt).}\quad
\texttt{[39] L7--L9: The Gagauz are an Oghuz Turkic ethnic group native to}
\texttt{southern Moldova and southwestern Ukraine.}\par\smallskip
\textbf{Later find/open sequence (messages 113--119).}\par
\texttt{browser.find(\{``cursor'': 68, ``pattern'': ``forced abdication of King}
\texttt{Michael''\})}\par
\texttt{browser.open(\{``cursor'': 68, ``loc'': 280, ``num\_lines'': 70\})}\par
\texttt{[73] L297--L309: The final act was the forced abdication of King Michael}
\texttt{and the proclamation of the Romanian People's Republic [\ldots]. [The]}
\texttt{1948 [\ldots] constitution [\ldots] reserved ultimate authority for the party.}
}

Having resolved these clue entities, the teacher opens a population-genetics
article and then the exact four-group source passage:

\caseheading{verifygreen}{Native excerpt C: retrieve and inspect decisive evidence}
{\footnotesize\raggedright
\textbf{Assistant reasoning (message 80).} ``Find cluster.''\par\smallskip
\textbf{Tool call.}\quad
\texttt{browser.find(\{``cursor'': 48, ``pattern'': ``form a cluster''\})}\par\smallskip
\textbf{Tool response (message 81).}\par
\texttt{L0: match at L452}\par
\texttt{L1: form a cluster alongside Romanians, North Macedonians, and some Greek}\par
\texttt{L2: individuals, thus supporting PCA and FST results. This Eastern-Balkan cluster}\par
\texttt{L3: is then related with continental Greek and Western-Balkan population clusters}\par\smallskip
\textbf{Assistant reasoning (message 82).} ``Open lines.''\par\smallskip
\textbf{Tool call.}\quad
\texttt{browser.open(\{``cursor'': 48, ``loc'': 430, ``num\_lines'': 55\})}\par\smallskip
\textbf{Tool response (message 83, excerpt).}\par
\texttt{L451--L455: Herein, the Bulgarian samples form a cluster alongside}
\texttt{Romanians, North Macedonians, and some Greek individuals [\ldots].}
\texttt{This Eastern-Balkan cluster is then related with continental Greek and}
\texttt{Western-Balkan population clusters [\ldots].}\par\smallskip
\textbf{Updated reasoning (message 84).}
``This gives exact Bulgarian cluster with Romanians/North Macedonians [\ldots].
The question likely draws from older summary.''\par\smallskip
\textbf{Later tool call (message 86).}\quad
\texttt{browser.open(\{``cursor'': 5, ``loc'': 590, ``num\_lines'': 40\})}\par\smallskip
\textbf{Tool response (message 87, excerpt).}\par
\texttt{L603--L609: the whole genome SNP data situates Bulgarians in a cluster}
\texttt{with Romanians, Macedonians and Gagauzes [\ldots]}
}

The teacher then checks the exact four-group relation on the \emph{Bulgarians}
page. The returned passage states that whole-genome SNP data places Bulgarians
in a cluster with Romanians, Macedonians, and Gagauzes (messages 86--87). This
matches the anchor relation used to construct the question, but it is reached
through the teacher's own web search and page navigation.

\caseheading{teachgold}{Native excerpt D: final answer (message 129)}
{\footnotesize\raggedright
\textbf{Answer: Bulgarians}\par\smallskip
``The clues resolve as follows:\par
1. \textbf{Romanians}---King Michael's forced abdication and the proclamation
of the Romanian People's Republic both occurred on December 30, 1947; the
subsequent constitution concentrated authority in the Communist Party. Thus
the country is Romania. \texttt{[73:L297--L309]}\par
2. \textbf{Macedonians}---They are a South Slavic ethnic group native to
Macedonia. Vlachs, or Aromanians, also inhabited that region. Their reported
genetic lineages are additionally found among Greeks, matching the Hellenic
clue. \texttt{[20:L220--L224; 18:L424--L425; 17:L1930--L1941]}\par
3. \textbf{Gagauz}---The genetic literature explicitly describes the Gagauz
as Turkic-speaking. \texttt{[35:L522--L525]}\par
4. \textbf{The genetic-cluster clue}---Whole-genome SNP data are summarized as
placing \textbf{Bulgarians} in a cluster with Romanians, Macedonians, and
Gagauzes. A recent peer-reviewed genomic study likewise reports Bulgarian
samples clustering with Romanians and North Macedonians.
\texttt{[52:L603--L609; 50:L451--L455]}\par
Therefore, the ethnic group sought is the \textbf{Bulgarians}---meaning the
modern South Slavic people, not the medieval Turkic Bulgars.''
}

The stored answer is \texttt{bulgarians}; the extracted prediction is
\emph{Bulgarians}; and the answer judge records \texttt{is\_correct: true}.
This closes the recorded chain from long-tail proposal through acquisition,
question writing, independent tool use, and answer judgment.

\FloatBarrier

\section{Per-Example Provenance Records}
\label{app:lineage}

To reconstruct every denominator in Section~\ref{sec:experiments} while
separating generation, infrastructure, judging, and training outcomes, the
per-example schema records: (i) root-entity proposal, resolved root document, provenance,
round, search policy, request, and cache keys; (ii) grounded fact, role,
evidence span, source document, acquisition action, and graph-state IDs;
(iii) retained policy subset, continuation entity, recorded support added to the committed state, writer input, QA
revision, and filter decisions; and (iv) no-tool and teacher requests,
trajectories, tool interactions, predictions, judgments, retries,
infrastructure status, and SFT export ID.

\section{Limitations}
\label{sec:limitations}

The available corpus, grounded-fact extractor, and root distribution determine which
construction paths \method can produce. The current constructor uses three
policies and evaluates their seven nonempty policy subsets exactly, with at most
$3HT$ policy expansion steps per root. Larger policy libraries require
restricted candidate families or approximate subset selection.

\end{document}